\documentclass[10pt, a4paper, logo]{googledeepmind}
\usepackage{times}

\usepackage{latexsym}
\usepackage{natbib}
\usepackage{algorithm}
\usepackage{algpseudocode}
\usepackage{float}

\newcommand{\pacemeanstd}[2]{\mbox{#1{\fontsize{5.5}{6}\selectfont\color{black!65}$\pm$#2}}}
\newcommand{\pacemeanonly}[1]{#1}
\definecolor{PACEModel}{RGB}{242,242,242}
\definecolor{PACEBest}{RGB}{200,230,201}
\definecolor{PACESecond}{RGB}{255,249,196}

\title{PACE: Progress-Aware Curriculum from Execution Feedback for Agentic Reinforcement Learning}
\shorttitle{PACE: Progress-Aware Curriculum from Execution Feedback}
\newcommand{\affmark}[1]{\textsuperscript{#1}}
\author{%
  Hongyu~Wang\affmark{1,2,\textdaggerdbl,\dag}, Li~Wang\affmark{1,\textdaggerdbl}, Zhechen~He\affmark{1,3,\textdaggerdbl}, Haotian~Zhou\affmark{1,4}, Haoxuan~Ma\affmark{1,5}, Haoran~Xu\affmark{6}, Huiming~Wang\affmark{1},\\
  Lei~Lv\affmark{1}, Feng~Hong\affmark{1}, Mengyu~Zhou\affmark{1}, Dexin~Wang\affmark{1,\S}, Ruihui~Li\affmark{2,\S}, Xiaoxi~Jiang\affmark{1}, Guanjun~Jiang\affmark{1}\\[5pt]
  {\normalfont\fontsize{8}{10}\selectfont
   \affmark{1}Qwen Large Model Application Team, Alibaba\quad
   \affmark{2}Hunan University\quad
   \affmark{3}Lanzhou University\\
   \affmark{4}Shanghai Jiao Tong University\quad
   \affmark{5}Nanjing University\quad
   \affmark{6}Zhejiang University}\\[3pt]
  {\normalfont\fontsize{9}{12}\selectfont
   \textsuperscript{\textdaggerdbl}Equal contribution.\quad \textsuperscript{\dag}Work done during an internship at Alibaba.\quad
   \textsuperscript{\S}Corresponding authors.}%
}

\begin{abstract}
Reinforcement learning for LLM agents is costly because trajectory collection requires repeated model generation and environment interaction.
Partial rollouts from historical pre-error contexts avoid regenerating prefixes and concentrate exploration near failures, but their allocation must account for learning progress across failure modes and the changing relevance of historical contexts to the evolving policy.
We propose \textbf{PACE}, a \textbf{P}rogress-\textbf{A}ware \textbf{C}urriculum from \textbf{E}xecution Feedback that combines hierarchical curriculum scheduling, skill-conditioned on-policy self-distillation, and error-incidence-weighted policy updates.
PACE maintains a pool of pre-error contexts grouped by task type and diagnosed error type, then prioritizes categories with larger recent reductions in diagnosed error incidence.
Within each selected category, it favors contexts with lower prefix policy drift, less recent reuse, and larger predictive entropy differences relative to the task's initial context.
The current policy learns jointly from fresh partial and full-task rollouts using outcome advantages and skill-derived token-level advantages, with current category error incidence scaling their combination for local updates.
Full-task rollouts preserve learning from initial states and continually refresh the error statistics and context pool.
Experiments on ALFWorld, WebShop, and search-based question answering across two model sizes demonstrate the effectiveness of PACE.
\end{abstract}

\begin{document}
\raggedbottom
\maketitle

\section{Introduction}
\label{sec:introduction}

\noindent
\begin{minipage}[t]{0.49\linewidth}
\vspace{0pt}
Large language model (LLM) agents complete long-horizon tasks through sequences of decisions and environment interactions.
Collecting trajectories for reinforcement learning therefore incurs repeated generation and interaction costs \citep{yi2026pivotrl}.
When additional attempts begin from initial states, exploration at later decisions also requires generating the preceding interaction.
Partial rollouts from restored pre-error contexts instead allow the current policy to sample fresh continuations without regenerating historical prefixes \citep{guo2026pivoarl}.
They concentrate additional exploration near diagnosed failures while retaining task outcomes as learning signals, providing a targeted complement to full-task training.

Existing approaches address training allocation at different granularities.
Data selection improves training efficiency through online batch selection \citep{hong2024diversified,zhao2025differential} and pre-training corpus curation \citep{fan2025combatting,fan2026joint}.
\end{minipage}\hfill
\begin{minipage}[t]{0.48\linewidth}
\vspace{0pt}
    \centering
    \includegraphics[width=\linewidth,trim=0 1bp 0 0,clip]{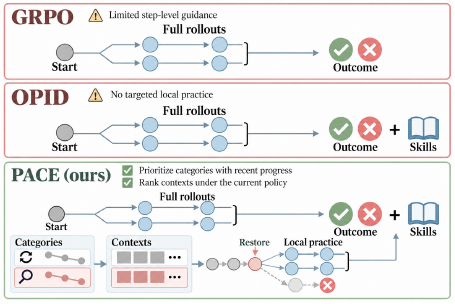}
    \captionof{figure}{GRPO uses outcome rewards, OPID adds skill feedback, and PACE further schedules local practice across error categories and contexts under the current policy.}
    \label{fig:pace_teaser}
\end{minipage}\par
\medskip

\noindent Task-level curricula adapt prompt selection to the current policy, with Prompt Curriculum Learning targeting intermediate difficulty \citep{gao2026prompt}.
Local sampling methods collect rollouts from demonstration trajectories or retry from pivotal erroneous turns \citep{yi2026pivotrl,guo2026pivoarl}.
The same ALFWorld task may fail because the agent cannot find an object, misses an action precondition, or loses track of the environment state.
These failures call for exploration from different execution contexts.
We study a complementary problem: allocating partial rollouts across a persistent pool of historical pre-error contexts as the policy evolves.
Failure modes exhibit different learning trends, and historical contexts can change in suitability for further practice.
We introduce \textbf{PACE}, a \textbf{P}rogress-\textbf{A}ware \textbf{C}urriculum from \textbf{E}xecution Feedback, which coordinates progress-guided error-category selection and policy-aware within-category context selection, as illustrated in Figure~\ref{fig:pace_teaser}.
This curriculum is integrated with skill-conditioned on-policy self-distillation and error-incidence-weighted policy updates.

At the category level, PACE distinguishes learning progress from error prevalence.
Historical pre-error contexts are grouped by task type and diagnosed error type using LLM-based trajectory analysis.
A high error incidence indicates that a failure mode is prevalent, but not whether it is becoming less frequent.
Drawing on progress-based curricula \citep{graves2017automated,matiisen2019teacher}, PACE prioritizes categories with larger recent reductions in diagnosed error incidence, under the hypothesis that these categories remain responsive to training.
Current error incidence separately weights the resulting local updates, retaining greater emphasis on prevalent errors among the selected categories.

Within each selected category, historical failure alone does not determine current practice priority.
PACE combines prefix policy drift, recent replay frequency, and predictive entropy difference to rank contexts.
Experience-replay research motivates accounting for policy divergence \citep{novati2019remember} and avoiding excessive sampling concentration \citep{schaul2015prioritized}.
Accordingly, PACE favors historical prefixes whose action-token log probabilities differ less between the source and current policies.
Penalizing recent replay frequency discourages repeatedly concentrating local practice on the same contexts.
PACE also compares predictive entropy at candidate and initial contexts, favoring larger differences to account for uncertainty relative to the \mbox{task's initial context.}

The current policy generates fresh partial rollouts from selected contexts and learns jointly from partial and full-task rollouts.
PACE adopts skill-conditioned on-policy self-distillation (OPSD) to complement outcome rewards with token-level feedback derived from skills extracted from completed trajectories \citep{zhao2026self,yang2026opid}.
Extracted skills condition post-rollout scoring rather than trajectory generation.
The resulting self-distillation advantages are combined with outcome advantages, and current category error incidence scales this combination for local PPO updates.
Thus, the curriculum determines which contexts receive additional practice, while OPSD and incidence weighting determine the learning signals and their relative influence.
Both rollout types provide skill feedback, whereas only full-task rollouts refresh category-level error statistics and supply new contexts to the pool.

Our contributions are threefold:

\begin{itemize}
    \item \textbf{Two-level curriculum for partial rollouts.}
    We coordinate progress-guided category allocation with policy-aware selection from a persistent pool of historical pre-error contexts.

    \item \textbf{Error-incidence-weighted local updates.}
    We integrate existing skill-conditioned OPSD with incidence-based weighting of the combined outcome and self-distillation advantages, adjusting the relative contribution of selected categories to local policy updates.

    \item \textbf{Empirical evaluation and ablation studies.}
    We evaluate PACE on ALFWorld, WebShop, and search-based question answering across two model sizes.
    Controlled ALFWorld ablations examine hierarchical scheduling, context-selection signals, \mbox{and error-incidence weighting.}
\end{itemize}

\section{Related Work}
\label{sec:related_work}

\paragraph{Curriculum learning and training-data allocation.}
Progress-based curricula adapt training allocation to the learner's changing performance.
\citet{graves2017automated} use learning-progress signals for bandit-based task selection, while \citet{matiisen2019teacher} consider both improvement and forgetting in teacher--student curriculum learning.
PCL selects intermediate-difficulty prompts using an online value model \citep{gao2026prompt}.
Selection also operates over historical experience. Prioritized Experience Replay prioritizes stored transitions by TD error \citep{schaul2015prioritized}, while Prioritized Level Replay selects training levels according to estimated learning potential \citep{jiang2021prioritized}.
At the training-example level, LESS uses gradient-based influence estimates \citep{xia2024less}, while DIEM reweights examples within the current training batch using gradient alignment \citep{tan2026dynamic}.
PACE extends curriculum allocation to historical pre-error contexts. Observed learning progress selects categories defined by task and error type, and a separate priority score selects contexts within each category.
Its distinction lies in this coordinated two-level selection rather than the use of learning progress alone.

\paragraph{Partial rollouts for agent training.}
Existing methods allocate additional exploration to intermediate contexts using different sources and selection signals.
PivotRL branches from demonstration prefixes using variation in continuation outcomes \citep{yi2026pivotrl}, while PivoARL identifies pivotal errors through structured reflection for targeted retries \citep{guo2026pivoarl}.
ARPO guides adaptive branching using entropy changes relative to the initial context \citep{dong2025arpo}.
PACE maintains a persistent pool of historical pre-error contexts and schedules partial rollouts through category-level and within-category selection.
Within each category, it combines a related entropy signal with prefix policy drift and recent replay frequency to select starting contexts for fresh continuations.
ReF-ER filters gradients from far-policy experience and constrains policy changes relative to replayed behaviors \citep{novati2019remember}. PACE uses prefix policy drift only for context selection.

\paragraph{Skill-conditioned self-distillation and update weighting.}
Skills provide reusable guidance for agent learning.
SkillRL builds and evolves a skill library \citep{xia2026skillrl}, while SkillRise learns skill curation from downstream outcomes in sequences of related tasks \citep{yao2026skillrise}.
SKILL0 selects skills by their helpfulness to the current policy and progressively reduces the skill budget \citep{lu2026skill0}.
OPSD provides supervision from a teacher conditioned on privileged information \citep{zhao2026self}. Skill-SD conditions the teacher on skills and uses an importance-weighted reverse-KL objective \citep{wang2026skill}.
OPID extracts skills from completed trajectories and adds a skill-conditioned token-level self-distillation advantage to the outcome advantage \citep{yang2026opid}.
GiGPO constructs episode- and step-level advantages through trajectory grouping \citep{feng2026group}, while RLSD uses privileged-context scoring to modulate token-level update magnitudes \citep{yang2026self}.
PACE adopts OPID's skill-conditioned advantage formulation and combines it with curriculum scheduling and error-incidence-weighted local PPO updates.
Incidence weighting scales outcome and self-distillation advantages together, emphasizing prevalent errors in local PPO updates.

\section{Method}
\label{sec:method}

\subsection{Overview and Error Feedback}
\label{sec:pace_setup}
\begin{figure}[t]
\centering
\includegraphics[width=\textwidth]{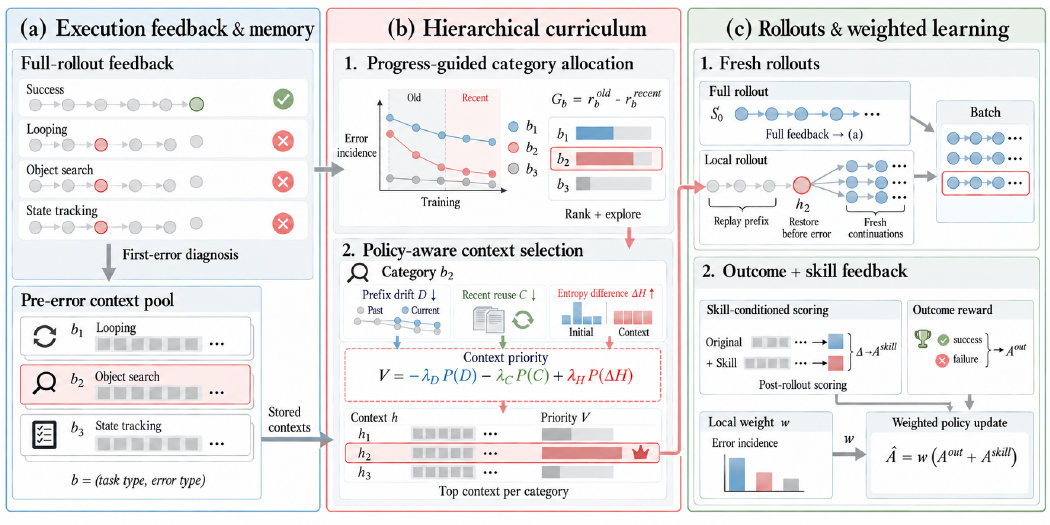}
\caption{PACE training loop. Prior full-rollout statistics guide category allocation by $G$ and context selection by $V$. Fresh full and local rollouts provide outcome and skill feedback, with incidence weights $w$ scaling combined local advantages. Full-rollout diagnoses refresh statistics and contexts for subsequent iterations.}
\label{fig:pace_framework}
\end{figure}

A language agent samples actions from $\pi_\theta(a_t\mid h_t)$, where $h_t$ contains the task and observed interaction history. The environment has state $s_t$, which need not be fully observable. For task $x\sim\mathcal D$, a completed trajectory $\tau$ receives reward $R(\tau)$. We optimize performance from task initial states:
\begin{equation}
 J(\theta)=\mathbb E_{x\sim\mathcal D,\,\tau\sim\pi_\theta(\cdot\mid x)}[R(\tau)].
 \label{eq:pace_task_objective}
\end{equation}
Let $\theta_k$ be the policy at the start of training iteration $k$.
As illustrated in Figure~\ref{fig:pace_framework}, PACE uses preceding full-task rollout statistics to allocate additional training through partial rollouts. These are fresh continuations from restored historical pre-error contexts.
Learning progress $G$ selects error categories, context priority $V$ selects a starting context within each category, and error-incidence weight $w$ scales local updates.
Partial and full-task rollouts jointly train the policy using outcome advantages and the skill-conditioned self-distillation advantage formulation of OPID \citep{yang2026opid}.
PACE combines this existing learning signal with two-level scheduling and error-incidence weighting.
New full-task rollout diagnoses refresh the statistics and context pool for subsequent iterations.
Algorithm~\ref{alg:pace} in Appendix~\ref{app:pace_protocol} summarizes \mbox{the training procedure.}

\paragraph{Pool of error contexts.}
An external diagnostic model identifies the earliest step it judges erroneous in each failed full-task rollout and assigns a type from a fixed taxonomy.
The policy-visible context immediately before that action becomes a candidate for the pool.
Diagnosed failures are grouped into error categories $b=(q,e)$, where $q$ is the environment-defined task type and $e$ the diagnosed error type. The task type is the ALFWorld task type, WebShop goal category, or Search data source.
Valid diagnoses contribute to category-level error statistics, while candidate contexts enter the pool only after admission checks, including a check for sufficient remaining action budget.
Each case stores its task identifier, pre-error context and action tokens, source-policy log probabilities, restoration metadata, and replay history for subsequent scheduling and local training.
The valid candidate set at iteration $k$ is $\mathcal C_{b,k}$.
Appendix~\ref{app:pace_protocol} specifies admission checks, the shared taxonomy, and environment adapters.

\subsection{Category Allocation by Learning Progress}
\label{sec:pace_curation}

PACE begins with a warmup phase using only full-task rollouts to initialize the context pool and error statistics.
In subsequent iterations $k$, the scheduler compares two adjacent, nonoverlapping windows of completed full-task rollouts from preceding iterations, denoted $\mathrm{old}$ and $\mathrm{recent}$.

For window $v$, $N_{q,k}^{v}$ counts ordinary full-task rollouts of identifiable task type $q$ without environment errors, including successes and failures without valid diagnoses.
Among these rollouts, $N_{b,k}^{v}$ counts failures whose earliest diagnosed error is validly localized and assigned type $e$, for error category $b=(q,e)$.
We define diagnosed error incidence $r$ and observed learning progress $G$ as
\begin{equation}
 r_{b,k}^{v}=\frac{N_{b,k}^{v}}{N_{q,k}^{v}},\qquad
 G_{b,k}=r_{b,k}^{\mathrm{old}}-r_{b,k}^{\mathrm{recent}}.
 \label{eq:pace_progress}
\end{equation}
An error category is eligible only if both window denominators are positive, $\mathcal C_{b,k}\neq\emptyset$, and $G_{b,k}>0$.
Let $M_{\mathrm{rank}}$ and $M_{\mathrm{rand}}$ denote the allocation caps for progress-ranked and randomly selected error categories.
PACE first selects up to $M_{\mathrm{rank}}$ eligible categories in descending order of $G_{b,k}$, then randomly selects up to $M_{\mathrm{rand}}$ distinct categories from the remaining eligible set to maintain coverage within that set.

Error incidence measures prevalence, whereas $G$ measures its recent reduction.
Inspired by progress-based curricula \citep{graves2017automated,matiisen2019teacher}, PACE uses larger reductions as a heuristic signal of greater potential for continued learning and prioritizes these error categories for partial rollouts.
Categories without positive observed progress receive no local allocation but continue to be trained through full-task rollouts.
Appendix~\ref{app:pace_incidence_counts} specifies counting rules, window indexing, and allocation caps.

\subsection{Context Selection under the Current Policy}
\label{sec:pace_valuation}

Within each selected error category, PACE ranks cases using prefix policy drift $D$, recent replay frequency $C$, and predictive entropy difference $\Delta H$.
These signals describe how recorded action probabilities have changed, how often a context has recently contributed to training, and its predictive uncertainty relative to the task's initial context.

\paragraph{Prefix policy drift $D$.}
Consider case $i$ with $L_i>0$ aligned action-content tokens preceding the diagnosed error.
Let $k_i$ denote the source-policy iteration, and let $h_{i,j}$ be the recorded causal context for token $a_{i,j}$.
Both policies are evaluated on identical recorded histories.
Lower $D$ favors prefixes whose recorded action probabilities have changed less since collection, aiming to keep historical starting contexts relevant to the evolving policy.
Drift measures changes in recorded action probabilities rather than their absolute likelihood.
The mean absolute log-probability difference is
\begin{equation}
 \begin{aligned}
 D_{i,k}=\frac{1}{L_i}\sum_{j=1}^{L_i}
 \Bigl|&\log\pi_{\theta_k}(a_{i,j}\mid h_{i,j})\\
       &-\log\pi_{\theta_{k_i}}(a_{i,j}\mid h_{i,j})\Bigr|.
 \end{aligned}
 \label{eq:pace_discrepancy}
\end{equation}

\paragraph{Recent replay frequency $C$.}
Replay frequency $C_{i,k}$ counts valid local training uses of case $i$ within a recent window, once per rollout group.
Penalizing this count discourages repeated concentration on the same cases.
Probes and failed restorations do not count as training uses.

\paragraph{Predictive entropy difference $\Delta H$.}
Inspired by ARPO's entropy-based adaptive rollout mechanism \citep{dong2025arpo}, we use predictive entropy differences to prioritize partial rollouts from historical contexts.
The same current policy generates independent short probes from the task's initial context $x_i^{\mathrm{initial}}$ and candidate context $x_i^{\mathrm{fork}}$.
We estimate predictive entropy as the mean full-vocabulary token entropy over each short probe, including reasoning and action text.
We define
\begin{equation}
 \Delta H_{i,k}=H_{\theta_k}(x_i^{\mathrm{fork}})
               -H_{\theta_k}(x_i^{\mathrm{initial}}).
 \label{eq:pace_entropy_increment}
\end{equation}
PACE favors larger entropy differences to focus additional exploration on contexts with greater predictive uncertainty relative to the task's starting point; the differences need not be positive.

\paragraph{Combined context priority.}
Let $\mathcal C'_{b,k}\subseteq\mathcal C_{b,k}$ denote the candidates remaining after selection-time filtering, and let $P_{b,k}$ be the ascending percentile rank within this set.
Percentile ranks place the three signals on a common scale despite their different numerical ranges.
Using nonnegative coefficients $\lambda_D$, $\lambda_C$, and $\lambda_H$, we define
\begin{equation}
 \begin{aligned}
 V_{i,k}={}&-\lambda_D P_{b,k}(D_{i,k})
            -\lambda_C P_{b,k}(C_{i,k})\\
          &+\lambda_H P_{b,k}(\Delta H_{i,k}).
 \end{aligned}
 \label{eq:pace_case_score}
\end{equation}
For every selected error category with admissible candidates, PACE chooses $i_b^*=\arg\max_{i\in\mathcal C'_{b,k}}V_{i,k}$, including for randomly selected categories.
Categories with an empty filtered candidate set contribute no local group.

The priority score $V$ selects starting contexts for fresh continuations, while the error-incidence weight $w$ separately scales the resulting local policy updates.
Appendix~\ref{app:pace_case_details} specifies candidate filtering, percentile normalization, tie handling, replay windows, and probe settings.

\subsection{Learning from Selected Contexts}
\label{sec:pace_learning}
PACE implements the schedule through intermediate-context sampling \citep{yi2026pivotrl}.
Recorded pre-error actions restore the context in the native environment and count toward the original episode budget.
The current policy samples $K$ fresh continuations using only the remaining budget, without historical hints or skill guidance. Skills condition \mbox{post-rollout scoring only.}
The policy conditions on the task and observed interaction history rather than the underlying environment state.

Each selected error category contributes one context and one local group. For group budget $B$, scheduled local groups satisfy $n_k\le M$, where $M=M_{\mathrm{rank}}+M_{\mathrm{rand}}$, and $B-n_k$ groups start from task initial states.
Unused local capacity becomes full rollouts before execution.
Only valid newly generated response tokens enter optimization, excluding historical prefixes, probes, and observations.
The selected contexts form an auxiliary starting-state distribution whose value is evaluated through complete initial-state tasks.
A restoration failure after scheduling is distinct from an unused local allocation. It masks the affected group rather than automatically converting its slot to a new full rollout.
Appendix~\ref{app:pace_recovery} specifies \mbox{these failures and masks.}

\subsection{Policy Optimization Weighted by Error Incidence}
\label{sec:pace_optimization}

\paragraph{Outcome advantage.}
A response row is the generated response for one environment decision.
Let $u$ index rows and $t$ index tokens within a row.
Each row has its original prompt $x_u$, response tokens $a_{u,t}$, valid-token mask $M_{u,t}$, and outcome score $q_u$.
The score equals the episode reward, minus a penalty $\eta_{\mathrm{inv}}$ if that row's action is invalid.
For rollout group $g(u)$, the baseline $\bar q_{g(u)}$ is the mean over its flattened response rows for action steps, rather than an equally weighted mean over completed trajectories.
The outcome advantage is
\begin{equation}
 A^{\mathrm{out}}_{u,t}=(q_u-\bar q_{g(u)})M_{u,t}.
 \label{eq:pace_outcome_advantage}
\end{equation}
Outcome scores are centered within each rollout group without division by a group standard deviation.
The baseline does not use a learned critic.

\paragraph{Skill distillation advantage.}
An external model extracts step-level and episode-level skills from completed trajectories.
The corresponding skill context for row $u$ is denoted by $z_u$.
The frozen rollout policy $\pi_{\mathrm{old}}=\pi_{\theta_k}$ scores the same generated response under its original context and the corresponding skill-augmented context \citep{zhao2026self,yang2026opid}.
Following OPID \citep{yang2026opid}, we convert skill-conditioned log-probability differences into token-level advantages. For valid tokens with guidance, the skill distillation advantage is
\begin{equation}
 A^{\mathrm{skill}}_{u,t}
 =\alpha_{\mathrm{skill}}\,\operatorname{sg}\!\left[
 \log\frac{\pi_{\mathrm{old}}(a_{u,t}\mid x_u,z_u,a_{u,<t})}
 {\pi_{\mathrm{old}}(a_{u,t}\mid x_u,a_{u,<t})}
 \right].
 \label{eq:pace_skill_advantage}
\end{equation}
Here, $\operatorname{sg}$ denotes stop-gradient and $\alpha_{\mathrm{skill}}$ controls the scale of the skill signal.
The advantage is zero without valid guidance or on masked tokens.
It is added without further centering within the rollout group.
Hyperparameters and skill routing are specified in Appendix~\ref{app:pace_optimization_details}.

\paragraph{Weighting by error incidence.}
Among selected error categories, incidence weighting gives greater relative weight to errors that remain more prevalent in full-task rollouts.
For a selected error category $b=(q,e)$, we smooth its recent incidence with Beta$(1,1)$ pseudocounts:
\begin{equation}
 \widetilde r_{b,k}=\frac{N_{b,k}^{\mathrm{recent}}+1}
 {N_{q,k}^{\mathrm{recent}}+2}.
 \label{eq:pace_smoothed_incidence}
\end{equation}
These are the same recent-window counts used for scheduling at iteration $k$.
Let $\mathcal B_k$ be the set of error categories supplying the scheduled local rollout groups.
For nonempty $\mathcal B_k$, the relative weight is
\begin{equation}
 w_{b,k}=\frac{\widetilde r_{b,k}}
 {|\mathcal B_k|^{-1}\sum_{b'\in\mathcal B_k}\widetilde r_{b',k}}.
 \label{eq:pace_relative_weight}
\end{equation}
All continuations in a local group share their category's weight, without additional weight clipping.
Full-rollout rows use $w_u=1$, while valid partial-rollout rows use their category's $w_{b,k}$.
No local incidence weights are needed when $\mathcal B_k$ is empty.
The combined advantage is
\begin{equation}
 \widehat A_{u,t}
 =w_u\bigl(A^{\mathrm{out}}_{u,t}+A^{\mathrm{skill}}_{u,t}\bigr).
 \label{eq:pace_weighted_advantage}
\end{equation}
The three quantities have distinct roles: $G$ allocates error categories, $V$ selects a context within each category, and $w$ scales the combined outcome and skill learning signal.
Skill feedback enters the PPO advantage rather than a \mbox{separate distillation loss.}

We use the PPO surrogate \citep{schulman2017proximal} with dual clipping \citep{ye2020mastering}, applied to $\widehat A$, and a separate KL regularizer of coefficient $\beta_{\mathrm{KL}}$.
The reference $\pi_{\mathrm{ref}}$ stays frozen at RL initialization, unlike the per-iteration $\pi_{\mathrm{old}}$.
Incidence weights do not scale KL, and no entropy bonus is used.
Both losses use valid new response tokens. Flattened response rows, row replication, and microbatch reduction affect effective training weights. All scheduling and component comparisons retain these optimization rules, together with skill feedback, pool maintenance, candidate filtering, and restoration procedures, except for the components explicitly varied.
Appendix~\ref{app:pace_optimization_details} gives the full objective and reduction rules.
After each iteration, valid local groups update replay counts, and diagnoses from full-task rollouts refresh category statistics and the context pool. Algorithm~\ref{alg:pace} summarizes training.

\begin{table}[t!]
\centering
\begingroup
\renewcommand{\pacemeanstd}[2]{#1}
\renewcommand{\pacemeanonly}[1]{#1}
\fontsize{7}{8}\selectfont
\setlength{\tabcolsep}{1.4pt}
\renewcommand{\arraystretch}{1.1}
\resizebox{\textwidth}{!}{%
\begin{tabular}{@{}l*{18}{c}@{}}
\toprule
& \multicolumn{7}{c}{\textbf{ALFWorld}} & \multicolumn{8}{c}{\textbf{Search-based QA}} & \multicolumn{2}{c}{\textbf{WebShop}} & \textbf{Overall} \\
\cmidrule(lr){2-8}\cmidrule(lr){9-16}\cmidrule(lr){17-18}\cmidrule(lr){19-19}
\textbf{Method} & Pick & Look & Clean & Heat & Cool & Pick2 & \textbf{Avg} & NQ & Triv & Pop & Hotp & 2Wiki & MuS & Bam & \textbf{Avg} & Score & Succ. & \textbf{Avg} \\
\midrule
\rowcolor{PACEModel}\multicolumn{19}{l}{\textbf{\textit{Qwen3-4B}}} \\
\raisebox{0pt}{Vanilla} & \pacemeanstd{61.44}{6.97} & \pacemeanstd{28.23}{9.27} & \pacemeanstd{23.28}{2.99} & \pacemeanstd{22.44}{4.38} & \pacemeanstd{13.04}{3.97} & \pacemeanstd{22.56}{2.34} & \pacemeanstd{30.11}{2.71} & \pacemeanstd{28.78}{0.07} & \pacemeanstd{48.77}{0.04} & \pacemeanstd{30.56}{0.09} & \pacemeanstd{26.73}{0.45} & \pacemeanstd{30.14}{0.13} & \pacemeanstd{7.20}{0.08} & \pacemeanstd{22.40}{0.83} & \pacemeanstd{27.80}{0.14} & \pacemeanstd{15.32}{2.17} & \pacemeanstd{1.56}{0.64} & \pacemeanonly{22.12} \\
\raisebox{0pt}{OPSD} & \pacemeanstd{65.68}{2.13} & \pacemeanstd{25.00}{6.65} & \pacemeanstd{23.71}{3.26} & \pacemeanstd{33.33}{10.88} & \pacemeanstd{16.85}{3.71} & \pacemeanstd{23.78}{3.07} & \pacemeanstd{33.12}{1.80} & \pacemeanstd{28.09}{0.10} & \pacemeanstd{47.05}{0.05} & \pacemeanstd{30.03}{0.11} & \pacemeanstd{25.05}{0.44} & \pacemeanstd{29.68}{0.15} & \pacemeanstd{7.16}{0.08} & \pacemeanstd{24.00}{0.85} & \pacemeanstd{27.30}{0.14} & \pacemeanstd{13.22}{0.78} & \pacemeanstd{2.73}{0.45} & \pacemeanonly{22.80} \\
\raisebox{0pt}{GRPO} & \pacemeanstd{88.98}{2.19} & \pacemeanstd{67.74}{7.90} & \pacemeanstd{76.72}{1.00} & \pacemeanstd{73.08}{2.56} & \pacemeanstd{78.26}{3.55} & \pacemeanstd{73.17}{3.45} & \pacemeanstd{77.55}{1.35} & \pacemeanstd{46.54}{0.11} & \pacemeanstd{62.85}{0.07} & \pacemeanstd{43.20}{0.16} & \pacemeanstd{40.27}{0.77} & \pacemeanstd{41.67}{0.26} & \pacemeanstd{14.85}{0.12} & \pacemeanstd{40.80}{1.20} & \pacemeanstd{41.45}{0.21} & \pacemeanstd{76.91}{1.61} & \pacemeanstd{63.87}{0.75} & \pacemeanonly{63.13} \\
\raisebox{0pt}{GRPO+OPSD} & \pacemeanstd{84.75}{1.96} & \pacemeanstd{51.61}{13.17} & \pacemeanstd{56.47}{5.34} & \pacemeanstd{78.21}{6.10} & \pacemeanstd{61.41}{6.49} & \pacemeanstd{56.71}{8.30} & \pacemeanstd{65.97}{5.21} & \pacemeanstd{48.06}{0.12} & \pacemeanstd{63.98}{0.08} & \cellcolor{PACESecond}\pacemeanstd{\underline{47.46}}{0.15} & \pacemeanstd{42.86}{0.70} & \pacemeanstd{44.02}{0.24} & \pacemeanstd{17.13}{0.10} & \pacemeanstd{41.60}{1.45} & \pacemeanstd{43.59}{0.23} & \pacemeanstd{82.40}{0.42} & \pacemeanstd{67.38}{0.98} & \pacemeanonly{61.48} \\
\raisebox{0pt}{LESS} & \pacemeanstd{24.58}{3.25} & \pacemeanstd{18.55}{3.09} & \pacemeanstd{34.91}{2.94} & \pacemeanstd{48.08}{1.28} & \pacemeanstd{37.50}{3.71} & \pacemeanstd{14.02}{5.76} & \pacemeanstd{30.02}{0.81} & \pacemeanstd{13.19}{0.14} & \pacemeanstd{29.27}{0.07} & \pacemeanstd{13.53}{0.06} & \pacemeanstd{15.36}{0.09} & \pacemeanstd{25.94}{0.07} & \pacemeanstd{2.15}{0.15} & \pacemeanstd{4.60}{0.77} & \pacemeanstd{14.86}{0.12} & \pacemeanstd{60.14}{2.66} & \pacemeanstd{24.22}{2.02} & \pacemeanonly{29.02} \\
\raisebox{0pt}{PCL} & \cellcolor{PACESecond}\pacemeanstd{\underline{91.95}}{1.62} & \pacemeanstd{75.81}{6.72} & \pacemeanstd{73.28}{2.99} & \pacemeanstd{76.92}{2.09} & \pacemeanstd{72.28}{2.08} & \pacemeanstd{66.46}{8.30} & \pacemeanstd{76.92}{0.91} & \pacemeanstd{46.59}{0.14} & \pacemeanstd{64.25}{0.07} & \pacemeanstd{45.59}{0.15} & \pacemeanstd{41.38}{0.73} & \pacemeanstd{39.99}{0.26} & \pacemeanstd{16.38}{0.13} & \pacemeanstd{42.40}{1.45} & \pacemeanstd{42.37}{0.24} & \pacemeanstd{80.51}{2.46} & \pacemeanstd{68.16}{2.88} & \pacemeanonly{64.54} \\
\raisebox{0pt}{DIEM} & \pacemeanstd{88.56}{1.62} & \pacemeanstd{67.74}{6.97} & \pacemeanstd{77.16}{2.94} & \pacemeanstd{70.51}{3.31} & \pacemeanstd{64.13}{5.47} & \pacemeanstd{62.80}{5.41} & \pacemeanstd{73.27}{1.67} & \pacemeanstd{46.40}{0.14} & \pacemeanstd{63.34}{0.07} & \pacemeanstd{45.93}{0.15} & \pacemeanstd{42.32}{0.79} & \pacemeanstd{43.55}{0.26} & \pacemeanstd{16.51}{0.14} & \pacemeanstd{42.40}{1.58} & \pacemeanstd{42.92}{0.26} & \pacemeanstd{78.77}{0.93} & \cellcolor{PACESecond}\pacemeanstd{\underline{68.75}}{2.92} & \pacemeanonly{63.32} \\
\raisebox{0pt}{Skill-SD} & \pacemeanstd{90.68}{1.69} & \cellcolor{PACEBest}\pacemeanstd{\textbf{95.16}}{1.86} & \pacemeanstd{83.19}{2.17} & \pacemeanstd{82.05}{4.68} & \pacemeanstd{78.26}{3.55} & \cellcolor{PACESecond}\pacemeanstd{\underline{81.10}}{2.34} & \cellcolor{PACESecond}\pacemeanstd{\underline{84.85}}{0.63} & \pacemeanstd{45.64}{0.13} & \pacemeanstd{62.13}{0.07} & \pacemeanstd{43.99}{0.16} & \pacemeanstd{39.43}{0.70} & \pacemeanstd{39.41}{0.24} & \pacemeanstd{15.44}{0.12} & \pacemeanstd{38.80}{1.39} & \pacemeanstd{40.69}{0.21} & \cellcolor{PACESecond}\pacemeanstd{\underline{83.30}}{2.06} & \pacemeanstd{68.55}{0.75} & \cellcolor{PACESecond}\pacemeanonly{\underline{67.16}} \\
\raisebox{0pt}{PivotRL} & \pacemeanstd{90.68}{3.25} & \pacemeanstd{65.32}{8.06} & \pacemeanstd{81.03}{4.67} & \pacemeanstd{76.92}{3.63} & \cellcolor{PACESecond}\pacemeanstd{\underline{82.07}}{1.09} & \pacemeanstd{69.51}{3.15} & \pacemeanstd{79.20}{1.23} & \pacemeanstd{46.40}{0.15} & \pacemeanstd{63.03}{0.08} & \pacemeanstd{45.43}{0.18} & \pacemeanstd{40.92}{0.76} & \pacemeanstd{43.46}{0.26} & \pacemeanstd{15.52}{0.10} & \pacemeanstd{39.20}{1.32} & \pacemeanstd{41.99}{0.22} & \pacemeanstd{71.01}{2.10} & \pacemeanstd{59.77}{2.43} & \pacemeanonly{62.19} \\
\raisebox{0pt}{OPID} & \pacemeanstd{90.25}{2.54} & \pacemeanstd{81.45}{4.06} & \pacemeanstd{84.48}{2.44} & \pacemeanstd{83.33}{2.56} & \cellcolor{PACESecond}\pacemeanstd{\underline{82.07}}{1.09} & \pacemeanstd{75.00}{2.34} & \pacemeanstd{83.39}{1.13} & \cellcolor{PACESecond}\pacemeanstd{\underline{49.14}}{0.13} & \cellcolor{PACEBest}\pacemeanstd{\textbf{64.76}}{0.08} & \pacemeanstd{43.88}{0.17} & \cellcolor{PACESecond}\pacemeanstd{\underline{45.89}}{0.79} & \cellcolor{PACEBest}\pacemeanstd{\textbf{44.97}}{0.28} & \cellcolor{PACESecond}\pacemeanstd{\underline{18.00}}{0.14} & \cellcolor{PACEBest}\pacemeanstd{\textbf{48.80}}{1.45} & \cellcolor{PACESecond}\pacemeanstd{\underline{45.06}}{0.24} & \pacemeanstd{79.16}{2.77} & \pacemeanstd{62.50}{3.25} & \pacemeanonly{66.43} \\
\raisebox{0pt}{SkillRise} & \pacemeanstd{86.02}{0.85} & \cellcolor{PACESecond}\pacemeanstd{\underline{89.52}}{1.61} & \cellcolor{PACESecond}\pacemeanstd{\underline{87.93}}{0.00} & \cellcolor{PACESecond}\pacemeanstd{\underline{84.62}}{0.00} & \pacemeanstd{77.72}{2.08} & \pacemeanstd{79.27}{1.41} & \pacemeanstd{84.22}{0.75} & \pacemeanstd{44.54}{0.13} & \pacemeanstd{62.04}{0.06} & \pacemeanstd{42.80}{0.15} & \pacemeanstd{39.76}{0.60} & \pacemeanstd{40.87}{0.22} & \pacemeanstd{14.73}{0.10} & \pacemeanstd{34.40}{1.19} & \pacemeanstd{39.88}{0.20} & \pacemeanstd{77.15}{1.54} & \pacemeanstd{67.97}{1.69} & \pacemeanonly{65.55} \\
\midrule
\raisebox{0pt}{\textbf{PACE}} & \cellcolor{PACEBest}\pacemeanstd{\textbf{93.64}}{2.13} & \pacemeanstd{84.68}{4.84} & \cellcolor{PACEBest}\pacemeanstd{\textbf{95.26}}{0.86} & \cellcolor{PACEBest}\pacemeanstd{\textbf{92.95}}{4.38} & \cellcolor{PACEBest}\pacemeanstd{\textbf{94.57}}{1.26} & \cellcolor{PACEBest}\pacemeanstd{\textbf{87.80}}{1.99} & \cellcolor{PACEBest}\pacemeanstd{\textbf{92.15}}{1.28} & \cellcolor{PACEBest}\pacemeanstd{\textbf{57.31}}{0.14} & \cellcolor{PACESecond}\pacemeanstd{\underline{64.74}}{0.08} & \cellcolor{PACEBest}\pacemeanstd{\textbf{57.56}}{0.17} & \cellcolor{PACEBest}\pacemeanstd{\textbf{52.28}}{0.66} & \cellcolor{PACESecond}\pacemeanstd{\underline{44.49}}{0.23} & \cellcolor{PACEBest}\pacemeanstd{\textbf{28.08}}{0.11} & \cellcolor{PACESecond}\pacemeanstd{\underline{44.00}}{0.92} & \cellcolor{PACEBest}\pacemeanstd{\textbf{49.78}}{0.04} & \cellcolor{PACEBest}\pacemeanstd{\textbf{86.19}}{0.75} & \cellcolor{PACEBest}\pacemeanstd{\textbf{72.66}}{0.64} & \cellcolor{PACEBest}\pacemeanonly{\textbf{73.79}} \\
\bottomrule
\end{tabular}
}
\endgroup
\caption{\textbf{Qwen3-4B performance across three benchmarks.} Values are mean percentages. Overall Avg equally weights the benchmarks. \textbf{Bold} and \underline{underlined} values indicate the best and second best results. Complete results with standard deviations for both model sizes appear in Appendix~\ref{app:pace_full_results}.}
\label{tab:pace_baselines}
\end{table}

\section{Experiments}
\label{sec:experiments}

\subsection{Experimental Setup}
\label{sec:evaluation_setup}
We evaluate Qwen3-1.7B and Qwen3-4B \citep{yang2025qwen3} on ALFWorld \citep{shridhar2020alfworld}, WebShop \citep{yao2022webshop}, and Search-based QA.
All trained methods use 200 training iterations and the final checkpoint. Vanilla uses the untrained base model.
PACE uses eight rollouts per group, with 32 groups for ALFWorld and WebShop and 128 for Search.
Ten full-rollout warmup iterations precede scheduling over adjacent five-iteration windows.
ALFWorld and WebShop select up to six progress-ranked and two random categories. Search selects up to 12 and four from at most 18 buckets defined by two training sources and nine error labels. Local caps are 8 of 32 groups and 16 of 128 groups, respectively. Each selected category supplies one local group, and unfilled capacity becomes full rollouts.
The complete context score uses $\lambda_D=\lambda_C=\lambda_H=1$.
Appendices~\ref{app:pace_protocol} and~\ref{app:baseline_implementation} provide full configurations and baseline adaptations, including GRPO \citep{shao2024deepseekmath}, curriculum, and skill-based methods.

In Table~\ref{tab:pace_baselines}, ALFWorld Avg is pooled micro success over all 274 tasks, comprising 140 Seen and 134 Unseen tasks. Search Avg equally weights seven dataset accuracies, and WebShop reports score and success on 128 tasks.
Main-result means and sample standard deviations summarize four evaluations of a fixed checkpoint per setting, using temperature 0.4, top-$p=1.0$, and one attempt per task. Task sets are fixed across methods.
Evaluation uses only the actor without training-time aids. Repetitions characterize decoding variability at that checkpoint, not variation across independently trained policies.
ALFWorld ablations report separate point estimates.
Appendix~\ref{app:pace_statistics} specifies aggregation, and Appendix~\ref{app:pace_full_results} gives the complete means and standard deviations.

\subsection{Main Results}
\label{sec:main_results}
Table~\ref{tab:pace_baselines} reports detailed Qwen3-4B results across three benchmarks. Qwen3-1.7B results appear in Appendix~\ref{app:pace_full_results}.
Overall Avg averages ALFWorld success, Search Avg, and the mean of WebShop score and success, giving equal weight to each benchmark.
Across the two model sizes, PACE achieves the highest mean on seven of eight aggregate metrics.
On 4B ALFWorld, its 92.15\% success exceeds the strongest baseline, Skill-SD, by 7.30 percentage points and OPID by 8.76 points.
On 1.7B ALFWorld, it exceeds SkillRise by 0.92 points.
Search gains over OPID are 5.63 and 4.72 points for 1.7B and 4B, respectively. Its 4B \mbox{Search Avg reaches 49.78\%.}

PACE leads WebShop score at both model sizes and success at 4B.
For 1.7B WebShop, OPID has higher success, 57.81\% versus 53.91\%, while PACE has higher graded task score.
These adapted systems share actor-only evaluation but differ in training mechanisms and auxiliary computation.
The full-only control in Section~\ref{sec:hierarchical_ablation} tests added local practice under the same learner.

\subsection{Training Dynamics and Data Use}
\label{sec:training_dynamics}
\label{sec:data_fraction}
\begin{figure}[t]
 \centering
 \begin{minipage}[t]{0.325\textwidth}
  \centering
  \includegraphics[width=\linewidth]{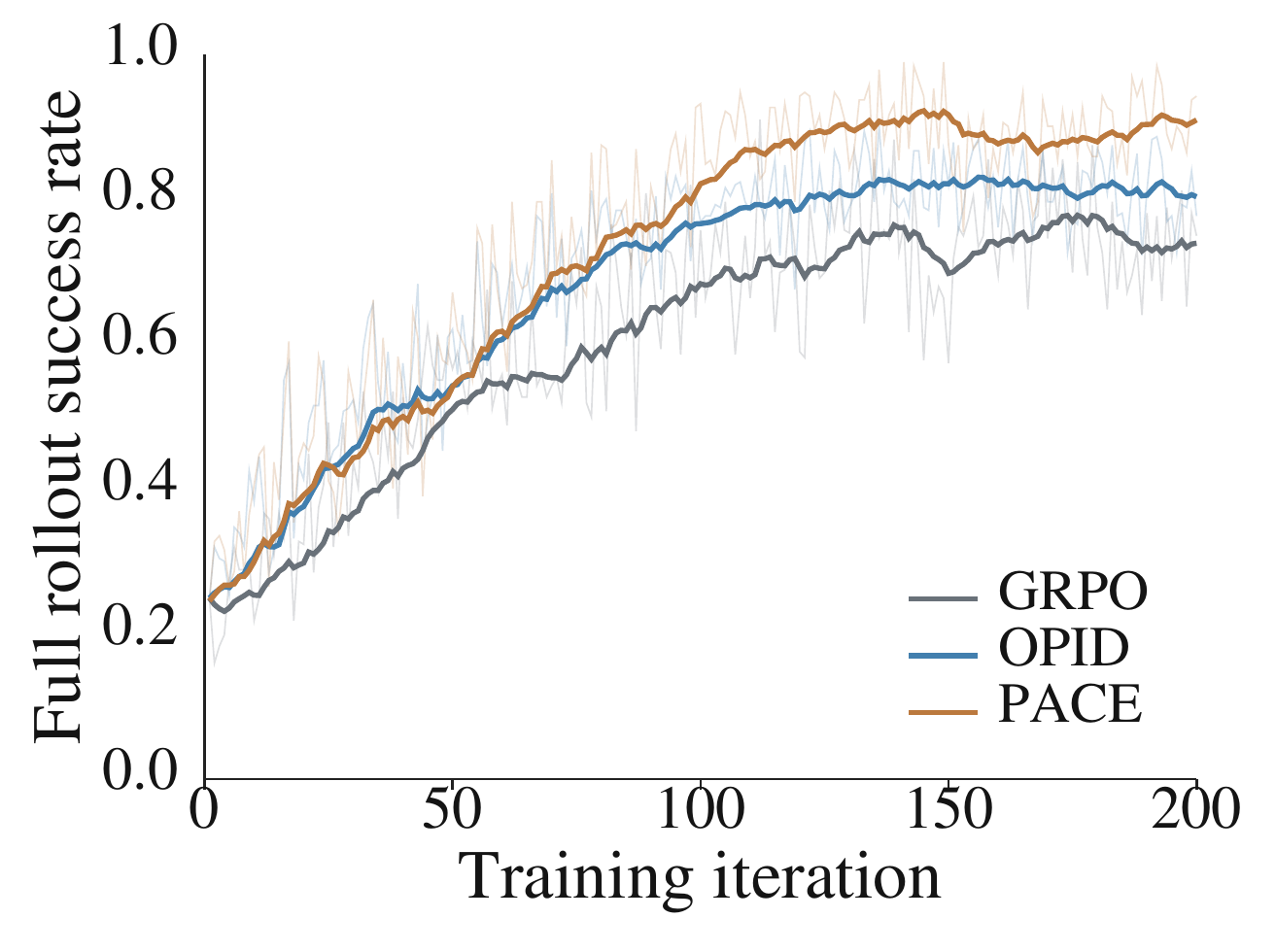}
  \par\vspace{-2pt}
  {\small (a) Full rollout success\par}
 \end{minipage}\hfill%
 \begin{minipage}[t]{0.325\textwidth}
  \centering
  \includegraphics[width=\linewidth]{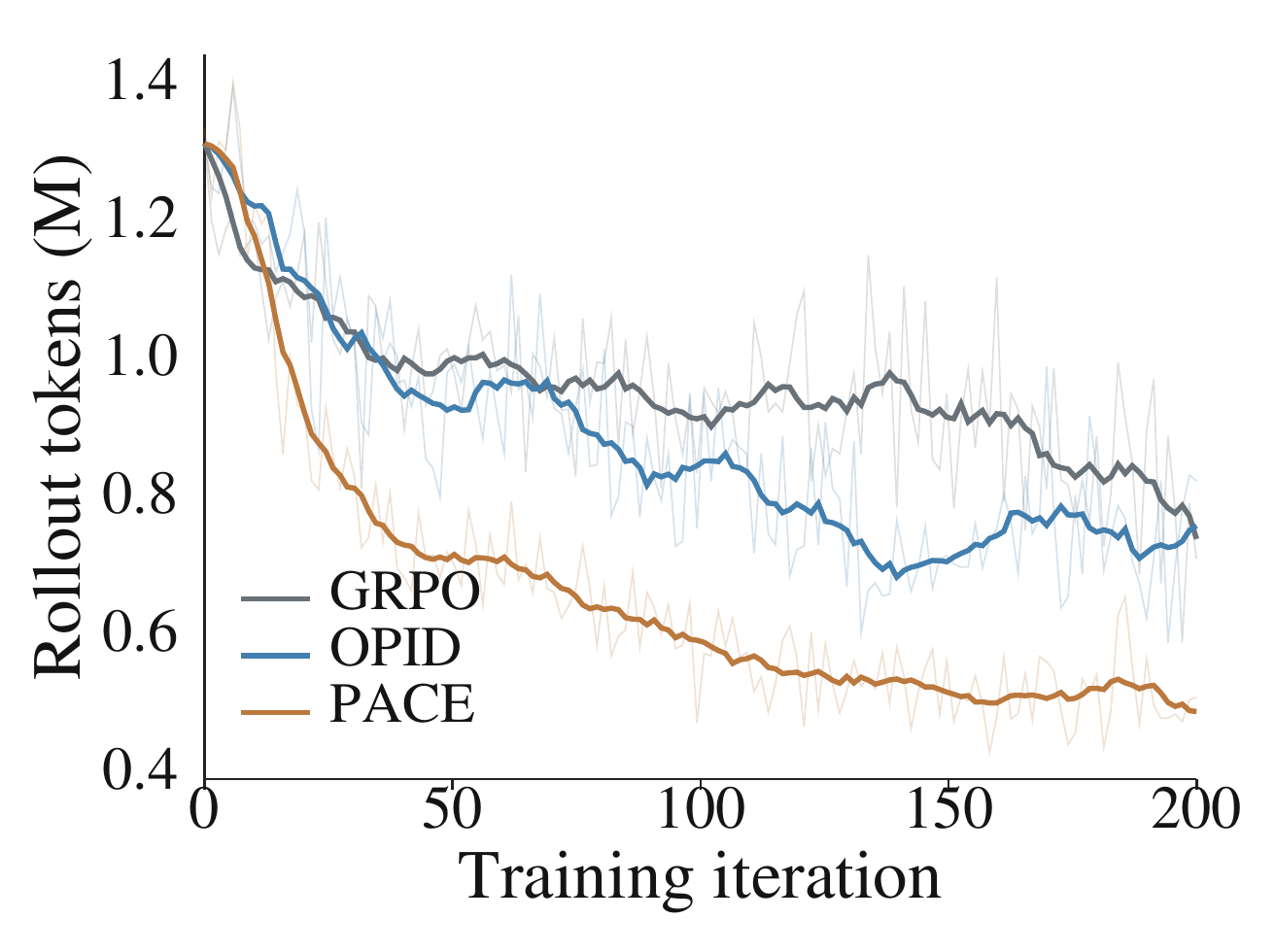}
  \par\vspace{-2pt}
  {\small (b) Rollout tokens\par}
 \end{minipage}\hfill%
 \begin{minipage}[t]{0.325\textwidth}
  \centering
  \includegraphics[width=\linewidth]{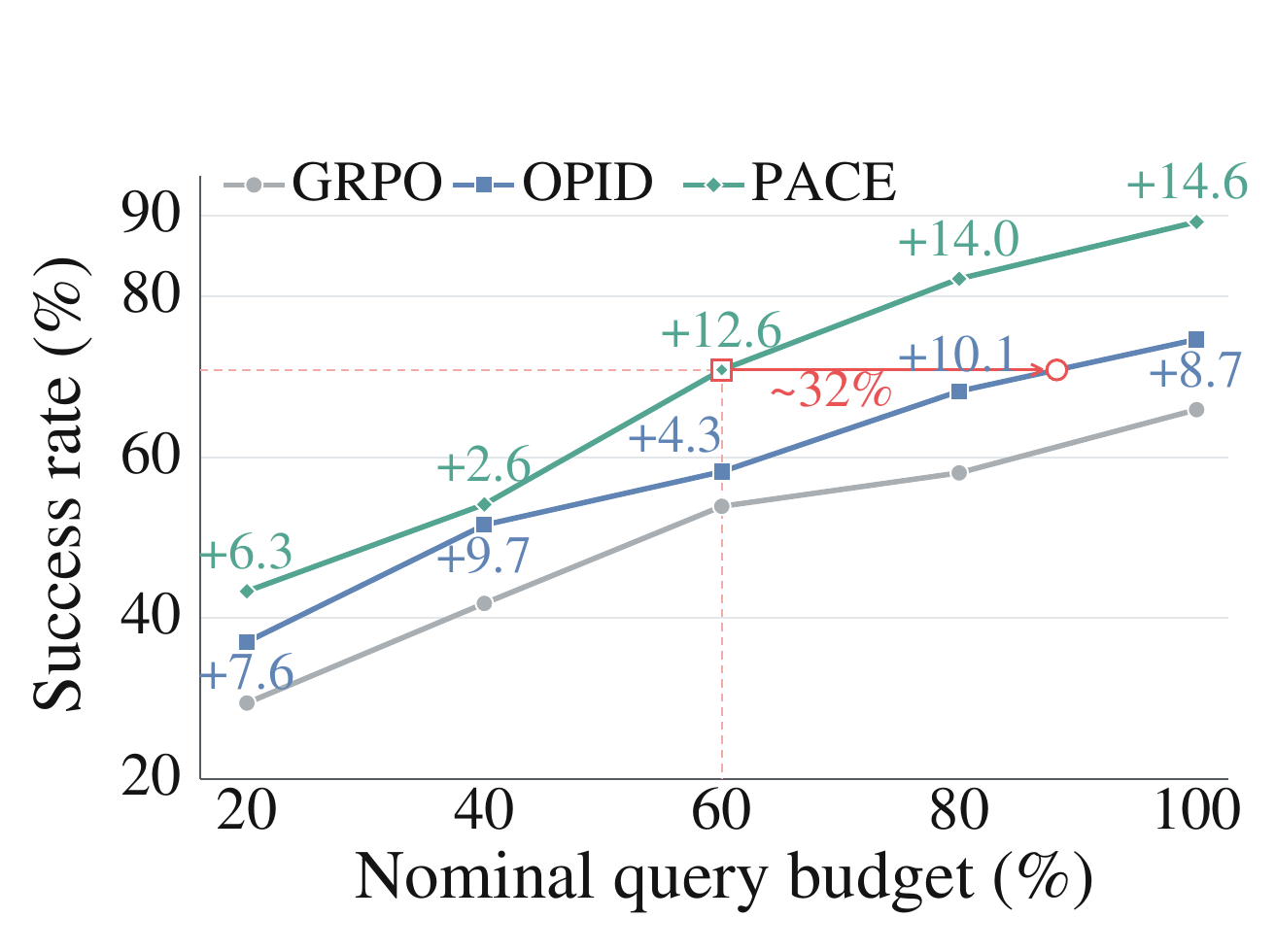}
  \par\vspace{-2pt}
  {\small (c) Nominal query budget\par}
 \end{minipage}
 \caption{Training dynamics and sample efficiency for Qwen3-4B on ALFWorld. (a) Success on full rollout data shared by all three runs. (b) Actor rollout tokens per iteration, in millions. (c) PACE achieves higher success across nominal query budgets. The marked 32\% reduction relative to OPID is estimated by linear interpolation.}
 \label{fig:pace_training_dynamics}
 \label{fig:pace_data_fraction}
\end{figure}

Figure~\ref{fig:pace_training_dynamics}(a,b) compares full-rollout success and actor rollout tokens for PACE, OPID, and GRPO.
Success uses only the full data covered by all three runs, excluding partial rollouts. PACE has higher success and lower actor generation volume \mbox{in later training.}

Token counts include newly generated actor responses from full and partial rollouts in each iteration, but exclude auxiliary computation and do not measure total training cost.

Figure~\ref{fig:pace_data_fraction}(c) shows PACE consistently outperforming OPID and GRPO across nominal query budgets, exceeding full-budget GRPO at 60\% of the budget.
At the marked success level, linear interpolation estimates approximately 32\% fewer nominal queries than OPID.
Appendix~\ref{app:pace_training_analysis} provides the calculation and task-type analysis. Appendix~\ref{app:pace_error_dynamics} examines error-pool composition.

\subsection{Practice Allocation}
\label{sec:hierarchical_ablation}
Table~\ref{tab:pace_hierarchy} evaluates Qwen3-4B ALFWorld under a shared learner, feedback, restoration rules, and local group cap.

\begin{table}[!ht]
\centering
\begin{minipage}[t]{0.48\linewidth}
\vspace{0pt}
\centering
\small
\setlength{\tabcolsep}{6pt}
\captionsetup{width=\linewidth}
\begin{tabular}{@{}llr@{}}
\toprule
Category allocation & Case selection & Success (\%) \\
\midrule
Full rollouts only & Not applicable & $83.94$ \\
Unrestricted random & Random & $85.77$ \\
\multicolumn{2}{l}{Recent-failure local practice} & $86.86$ \\
$G>0$, random & Random & $88.32$ \\
$G>0$, progress & Random & $88.69$ \\
$G>0$, random & By priority & $87.96$ \\
$G>0$, incidence & By priority & $89.78$ \\
\midrule
\textbf{PACE} & By priority & \textbf{92.70} \\
\bottomrule
\end{tabular}
\captionof{table}{Practice allocation on ALFWorld with Qwen3-4B. Scores are success rates at iteration 200 under a shared learner. All local variants share the same maximum partial rollout quota. PACE ranks eligible categories by progress.}
\label{tab:pace_hierarchy}
\end{minipage}\hfill
\begin{minipage}[t]{0.48\linewidth}
\vspace{0pt}
\centering
\small
\setlength{\tabcolsep}{6pt}
\captionsetup{width=\linewidth}
\renewcommand{\arraystretch}{1.08}
\begin{tabular}{@{}ccccr@{}}
\toprule
\multicolumn{3}{c}{Case selection} & Update & ALFWorld \\
\cmidrule(lr){1-3}\cmidrule(lr){4-4}\cmidrule(l){5-5}
$D$ & $C$ & $\Delta H$ & $w$ & Score (\%) $\uparrow$ \\
\midrule
$\times$ & $\checkmark$ & $\times$ & $\checkmark$ & $87.96$ \\
$\times$ & $\checkmark$ & $\checkmark$ & $\checkmark$ & \underline{91.24} \\
$\checkmark$ & $\times$ & $\checkmark$ & $\checkmark$ & $84.31$ \\
$\checkmark$ & $\checkmark$ & $\times$ & $\checkmark$ & $89.42$ \\
$\checkmark$ & $\checkmark$ & $\checkmark$ & $\times$ & $89.05$ \\
\midrule
$\checkmark$ & $\checkmark$ & $\checkmark$ & $\checkmark$ & \textbf{92.70} \\
\bottomrule
\end{tabular}
\captionof{table}{Component ablations on ALFWorld with Qwen3-4B. $\checkmark$/$\times$ indicate enabled/disabled components. Scores are success rates at iteration 200. Bold and underlined scores mark the best and second best results.}
\label{tab:pace_components}
\end{minipage}
\end{table}

All local variants retain ten full warmup iterations, error localization, candidate validity, gamefile deduplication, restoration, and incidence weighting. Unused capacity becomes full rollouts, so realized local counts can differ.
The unrestricted control omits positive-progress filtering. The two-by-two comparisons share the $G>0$ eligible set, crossing random or progress-ranked categories with random or priority-based contexts. The incidence alternative retains eligibility and context selection but ranks by smoothed recent incidence.
PACE reaches 92.70\% success, compared with 83.94\% for full-only training and 86.86\% for recent-failure local practice using only the latest full batch.
Positive-progress filtering improves random practice from 85.77\% to 88.32\%.
Within the same $G>0$ set, category ranking alone reaches 88.69\% and case priority alone reaches 87.96\%, whereas their combination reaches 92.70\%.
Replacing progress ranking with smoothed incidence ranking gives 89.78\%.

Within the positive-progress set, category ranking alone adds one successful task relative to random selection, while case priority alone removes one. Their combination adds 12 tasks and exceeds the single-layer variants by 4.01 and 4.74 points, respectively.
The factorial contrast is 4.38 percentage points before rounding. Context priority helps most under progress-ranked allocation. The recent-failure comparison does not isolate persistent storage alone.
Appendices~\ref{app:pace_statistics} and~\ref{app:pace_additional_ablation} give the calculation and control definitions.

\subsection{Context Selection and Update Weighting}
\label{sec:component_ablation}
Table~\ref{tab:pace_components} removes each selection signal or sets incidence weights to one.
Removing $D$, $C$, and $\Delta H$ reduces success by 1.46, 8.39, and 3.28 points, respectively. Uniform update weighting reduces success by 3.65 points.
Replay frequency has the largest effect among selection-signal removals. These effects do not form an additive decomposition of the total gain.
The complete score exceeds $C$ alone by 4.74 points. The $C$-only control retains progress ranking and incidence weighting, distinguishing it from random category selection despite their identical scores.

\section{Conclusion}
\label{sec:conclusion}
PACE allocates practice at the execution level by coordinating category allocation based on progress with context selection adapted to the current policy.
Across ALFWorld, WebShop, and search-based question answering, PACE achieves the strongest results on most aggregate metrics among the compared methods.
Controlled comparisons on ALFWorld show that the two selection levels work better together and that prioritizing recent learning progress improves local practice allocation.

\section*{Limitations}
\label{sec:limitations}

PACE prioritizes error categories that show recent learning progress when allocating local practice, while full rollouts continue to provide training from initial states. Reserving part of the local practice budget for persistent errors could broaden coverage, though it would leave fewer opportunities to revisit categories where the policy is already making progress. Future work could explore how to adjust this balance as the policy learns.

\raggedbottom
\begingroup
\Urlmuskip=0mu plus 1mu
\expandafter\def\expandafter\UrlBreaks\expandafter{\UrlBreaks\do a\do b\do c\do d\do e\do f\do g\do h\do i\do j\do k\do l\do m\do n\do o\do p\do q\do r\do s\do t\do u\do v\do w\do x\do y\do z\do A\do B\do C\do D\do E\do F\do G\do H\do I\do J\do K\do L\do M\do N\do O\do P\do Q\do R\do S\do T\do U\do V\do W\do X\do Y\do Z\do 0\do 1\do 2\do 3\do 4\do 5\do 6\do 7\do 8\do 9}
\bibliographystyle{conference}
\bibliography{references}
\endgroup
\clearpage
\appendix
\section{Implementation Details}
\label{app:pace_protocol}

\begin{algorithm}[t]
\caption{PACE training procedure}
\label{alg:pace}
\small
\begin{algorithmic}[1]
\Require Policy $\pi_\theta$, tasks $\mathcal D$, group budget $B$, allocation caps $M_{\mathrm{rank}},M_{\mathrm{rand}}$, $K=8$, $T=200$
\State Initialize the pool, statistics from full rollouts, and replay histories. Set $M\gets M_{\mathrm{rank}}+M_{\mathrm{rand}}$.
\For{training iteration $k=1,\ldots,T$}
 \State Set selected local contexts $\mathcal L_k\gets\varnothing$.
 \If{$k>10$}
  \State Compute full rollout incidences over $k-10,\ldots,k-6$ and $k-5,\ldots,k-1$, then $G$ using Eq.~\eqref{eq:pace_progress}.
  \State Retain error categories with observations in both windows, valid cases, and $G>0$.
  \State Initialize $\mathcal B_k^{\mathrm{alloc}}$ with up to $M_{\mathrm{rank}}$ error categories by descending $G$, then up to $M_{\mathrm{rand}}$ random remaining eligible categories. Break progress ties randomly.
  \For{each error category $b\in\mathcal B_k^{\mathrm{alloc}}$ in allocation order}
   \State For nonempty admissible set $\mathcal C'_{b,k}$, select the case with the highest $V$ and add it to $\mathcal L_k$, as detailed in Appendix~\ref{app:pace_case_details}.
  \EndFor
 \EndIf
 \State Discard probes. Allocate $|\mathcal L_k|$ local and $B-|\mathcal L_k|$ full query groups.
 \State Restore local contexts within their original action budgets and generate fresh full and partial trajectories.
 \State If any replica fails restoration, zero the entire local group's response masks for PPO and KL.
 \State Extract skill guidance from completed trajectories and diagnose errors in full rollouts.
 \State Flatten trajectories into response rows. Construct $A^{\mathrm{out}}$ and $A^{\mathrm{skill}}$, giving step skills priority.
 \State Let $\mathcal B_k$ contain the error categories represented in $\mathcal L_k$. Compute local incidence weights and $\widehat A$. Optimize dual-clipped PPO plus separate KL regularization on valid response tokens.
 \State Update replay histories from valid local groups.
 \State Refresh category statistics and the pool using only the diagnoses from full rollouts.
\EndFor
\end{algorithmic}
\end{algorithm}

\subsection{Error Pool and Category Allocation}

The shared replay pool holds at most 512 cases across all buckets.
An external Qwen3.8-Flash-125B judge receives the completed episode, task description, success indicator, and candidate critical steps.
Its structured output contains an earliest error index, error type and reason, an episode summary and skill, and up to five step skills.
All three environments share the fixed error labels \textnormal{invalid\_action}, \textnormal{missing\_precondition}, \textnormal{failed\_object\_search}, \textnormal{wrong\_object}, \textnormal{wrong\_receptacle}, \textnormal{state\_tracking}, \textnormal{loop\_or\_repetition}, \textnormal{inefficient\_plan}, \textnormal{other}, and \textnormal{none}.
WebShop and Search pass these labels directly to the diagnostic model, without an additional mapping specific to either environment.
The label \textnormal{none} denotes no diagnosed error and does not supply a bucket for local training.
No new error types are induced online.
The judge allows at most 256 concurrent workers and a completion length of 4,096 tokens.
Requests use JSON object output with thinking disabled on the server. Temperature and sampling cutoffs use server defaults.

\paragraph{ALFWorld incidence counts.}
\label{app:pace_incidence_counts}
Ordinary full trajectories with an identifiable task type contribute to $N_{q,k}^{v}$ before diagnosis validity is checked.
This denominator includes successes and failures without a valid diagnosis.
Environment or tool failures, partial trajectories, full fallbacks after failed replay, and trajectories with an unparseable task identifier are excluded from both counts.
Environment failures are recorded separately.

A failed trajectory contributes to $N_{b,k}^{v}$ only when analysis succeeds, confidence is at least $0.5$, the error reason is nonempty, and the error index is an integer within the trajectory with a nonempty observation at that position.
Missing or unknown labels map to \textnormal{other} if these conditions hold.
An explicit \textnormal{none} or \textnormal{no\_error} label contributes no error count.
Parsing failures, missing diagnoses, invalid error positions, empty reasons, and low confidence failures remain in the denominator but contribute to no bucket.
They are recorded as unlocalized failures and do not enter the pool.
These decisions use the structured fields delivered by the analyzer, including its analysis error flag.
Thus, the sum of error counts over a task type's buckets can be smaller than its full trajectory count because the latter also includes successes and unlocalized failures.

\paragraph{Admission and deduplication.}
Only failed full trajectories supply pool cases.
Admission requires a valid error index, a non-\textnormal{none} label and nonempty reason, judge confidence of at least $0.5$, and complete payloads for restoration and policy scoring.
The minimum remaining action budgets are six for ALFWorld, three for WebShop, and one for Search-based QA, as defined in Appendix~\ref{app:pace_environment_adapters}.
Successful trajectories may supply skills but are not admitted as error cases.
Incidence counting precedes pool admission. A valid diagnosis can contribute to an error count even when its context lacks sufficient remaining budget or complete restoration and policy scoring payloads.
The state identifier is the first 20 hexadecimal characters of a SHA-1 hash over the suffix of the task path, actions preceding the error, observation at the error state, and remaining action budget.
Deduplication therefore identifies repeated states rather than repeated tasks.
A later duplicate refreshes records for the source policy and diagnosis without adding a case or changing the existing bucket label.

\paragraph{Capacity management.}
The pool has a global capacity of 512, shared across buckets.
When over capacity, it first removes structurally unusable cases, then cases for which all eight partial continuations succeeded on each of two consecutive uses.
Remaining eviction decisions follow bucket quotas: each bucket receives up to four reserved positions, with residual capacity allocated in proportion to $\sqrt{r_{b,k}^{\mathrm{recent}}+10^{-4}}$ using largest remainders.
Eviction starts with the bucket furthest above its quota, breaking ties by lower current incidence and then older earliest case.
Within that bucket, older source iterations are removed first, followed by higher attempt counts and a stable tie break based on the state identifier.
If no bucket exceeds its quota, the oldest case is removed globally.
Thus, current incidence affects pool retention and update weighting, while recent incidence reductions determine category priority.

\paragraph{Warmup and allocation by progress.}
Iterations 1 to 10 use $B$ full groups each, with no category selection, case scoring, or partial rollout generation.
From iteration 11, the old and recent windows contain completed iterations $k-10$ through $k-6$ and $k-5$ through $k-1$, respectively.
\begin{equation}
 \begin{aligned}
 \mathcal W_k^{\mathrm{old}}&=\{k-10,\ldots,k-6\},\\
 \mathcal W_k^{\mathrm{recent}}&=\{k-5,\ldots,k-1\}.
 \end{aligned}
 \label{eq:pace_windows}
\end{equation}
The first comparison uses iterations 1 to 5 and 6 to 10. Subsequent comparisons shift both windows forward by one iteration.
Only countable full trajectories contribute to the windows. Successful trajectories and unlocalized failures remain in the denominator under the rules above.
Both denominators for the task type must be positive.
Buckets with missing observations, nonpositive progress, or no valid cases are ineligible.
The scheduler selects up to $M_{\mathrm{rank}}$ eligible buckets by descending $G$, then samples up to $M_{\mathrm{rand}}$ distinct buckets from the remaining eligible set. Table~\ref{tab:pace_environment_settings} gives the allocation caps.
Ties in $G$ are resolved randomly, not by current incidence.
In this regular phase, random exploration is restricted to buckets with positive progress.
In all three environments, each selected bucket contributes one case and one local group. The local group cap is $n_k\le M_{\mathrm{rank}}+M_{\mathrm{rand}}$, giving at most eight local groups for ALFWorld and WebShop and 16 for Search.
For ALFWorld, local allocation additionally enforces distinct \textnormal{gamefile}s and at most four partial groups per task type.
All selected buckets, including random exploration buckets, use the case priority score unless the experiment explicitly replaces the case selector.

\subsection{Case Scores and Probe Protocol}
\label{app:pace_case_details}

\paragraph{Prefix drift mask.}
$D$ compares source policy log probabilities with scores computed by the current policy with teacher forcing under identical recorded contexts.
The mean absolute difference uses aligned tokens in the action content strictly before the diagnosed error.
User input, environment observations, padding, the erroneous action, and its historical suffix are excluded.
This mask differs from the masks for probe entropy and policy loss.
Cases with no action tokens preceding the error satisfy $L_i=0$ and are excluded from the common candidate set for all selectors and ablations, rather than assigned zero drift.

\paragraph{Replay frequency window.}
$C_{i,k}$ counts actual training uses in the preceding 20 iterations.
A use requires that the case's local group contributes valid optimization rows.
Eight continuations from one case count as one use. Probes used only for scoring and replay failures count as zero.

\paragraph{Entropy probes.}
For a probe from context $x$, write $p_{k,j}^{x}(v)=\pi_{\theta_k}(v\mid x,y_{<j})$. With vocabulary $\mathcal V$ and $m_x$ generated probe tokens, its mean predictive entropy is
\begin{equation}
 H_{\theta_k}(x)=-\frac{1}{m_x}\sum_{j=1}^{m_x}
 \sum_{v\in\mathcal V}p_{k,j}^{x}(v)\log p_{k,j}^{x}(v).
 \label{eq:pace_probe_entropy}
\end{equation}
Here $y_{<j}$ is the generated probe prefix.

The same frozen current policy independently generates a probe from the initial context and a probe from the fork context, each with at most 32 tokens.
Entropy is the mean predictive entropy over the full vocabulary over the generated positions, including reasoning and text generated for actions.
Probes use temperature $1.0$, top-$p=1.0$, no top-$k$ truncation, and one sample per context.
Entropy accumulation stops at EOS or the first complete closing action tag, with matching that ignores letter case, or at the limit of 32 tokens.
Probes are neither submitted to the environment nor included in policy training.
They are discarded, and eight fresh continuations are generated from the selected context as it was before probing.
Neither historical hints nor extracted skills are included in these formal rollout prompts.

\paragraph{Candidate filtering and allocation constraints.}
All case selectors use the same base eligibility rules, including a nonempty action prefix preceding the error and complete information for restoration and policy scoring.
Let $\mathcal C_{b,k}$ be this valid candidate set before allocation constraints for the current iteration.
Buckets are processed in scheduling order.
A \textnormal{gamefile} identifies a concrete ALFWorld task instance, not a task type or error category.
Before scoring each bucket, candidates sharing a \textnormal{gamefile} with an already selected partial case are excluded for the current iteration. They are not deleted from the pool.
A task type that has reached four partial groups supplies no further case.
The remaining candidates form $\mathcal C'_{b,k}$.
Uniqueness of task instances applies only across partial groups, not within a group's eight continuations or across full groups.
Full and partial groups are not jointly deduplicated.

\paragraph{Percentile normalization and ties.}
All three percentiles are recomputed on $\mathcal C'_{b,k}$ after this filtering, not inherited from the unfiltered bucket.
For $n=|\mathcal C'_{b,k}|>1$ and $X\in\{D,C,\Delta H\}$, the percentile is
\begin{equation}
 P_{b,k}(X_{i,k})=
 \frac{\operatorname{midrank}_{\mathcal C'_{b,k}}(X_{i,k})-1}{n-1}.
 \label{eq:pace_midrank}
\end{equation}
Equal values receive their average ascending rank.
For a single valid candidate, all three percentiles equal $0.5$.
The complete configuration uses $\lambda_D=\lambda_C=\lambda_H=1$.
The selector maximizes $V$ over all remaining candidates, without a preliminary shortlist or subsampling.
\begin{equation}
 i_b^*=\arg\max_{i\in\mathcal C'_{b,k}}V_{i,k}.
 \label{eq:pace_case_selection}
\end{equation} An empty set contributes no partial group.
Exact score ties are broken with an independent reproducible random stream.

\paragraph{Local trajectory distribution.}
For local group $g$, let $h_g$ include the task and restored observed interaction history, and let $s_g$ be the restored environment state. The current policy generates $K$ independent continuations:
\begin{equation}
 \widetilde\tau_{g,j}\sim p_{\pi_{\theta_k}}(\cdot\mid h_g,s_g),
 \qquad j=1,\ldots,K.
 \label{eq:pace_local_rollout}
\end{equation}
Environment transitions enter this trajectory distribution, while the policy observes the task and interaction history rather than the underlying state.
The scheduled group allocation is
\begin{equation}
 n_k\le M,\qquad B_{\mathrm{full},k}=B-n_k.
 \label{eq:pace_batch_quota}
\end{equation}
where $M=M_{\mathrm{rank}}+M_{\mathrm{rand}}$.
Selected contexts define an auxiliary starting-state distribution. Fresh continuations follow the current policy but do not imply initial-state on-policy sampling.
Their utility is evaluated through complete tasks beginning from initial states.

\paragraph{Allocation shortfalls and replay failures.}
\label{app:pace_recovery}
Scheduling first assigns $n_k$ local groups and $B-n_k$ full groups, filling any unallocated local slots with full queries.
Failure during replay is a separate event: if any replica of a selected local start fails, every response row associated with that start receives a zero response mask.
The entire group is excluded from both PPO and KL and does not increment its case's replay count.
Masking a failed group does not itself replace its scheduled slot with a new full group. Any actual full-start fallback launch is counted separately in query accounting.

\paragraph{Relative weights.}
Current incidence uses the recent window of five iterations, with Beta$(1,1)$ smoothing $(N^{\mathrm{err}}+1)/(N^{\mathrm{full}}+2)$.
Dividing by the mean smoothed incidence over selected local buckets gives relative weights with mean one.
All eight continuations share their bucket's weight, with no additional clipping.
Full rollout rows retain weight one.
The weight multiplies the sum of outcome and skill distillation advantages, but not the KL regularizer.

\subsection{Training and Evaluation Settings}

All online training uses a budget of 200 training iterations, with eight rollouts per group.
Table~\ref{tab:pace_environment_settings} summarizes the environment and scheduling settings.
The detailed optimization settings below describe the Qwen3-4B ALFWorld implementation on one node with eight GPUs.
Policy prompts include up to five recent pairs of observations and actions, the current observation, admissible actions, and reasoning/action output tags.
They request step-by-step reasoning within think tags followed by one admissible action within action tags.
The Qwen chat template disables its built-in thinking mode. The prompt still explicitly requests these generated reasoning and action fields.
No case scores, error labels, historical hints, or skills are added to the actor prompt.
Table~\ref{tab:pace_settings} summarizes generation and optimization settings.

\paragraph{Training tasks and full query sampling.}
The ALFWorld training split contains 3,553 unique task files: 790 Pick, 308 Look, 650 Clean, 459 Heat, 533 Cool, and 813 Pick2.
For $F$ full groups, each of the six task types receives $\lfloor F/6\rfloor$ groups, with the remainder rotating across types by iteration.
Within each type, tasks are sampled uniformly with replacement.
Full groups are not deduplicated against one another or against partial groups. Task uniqueness applies only among the partial groups in an iteration.
Each selected full task generates eight independent trajectories.

\paragraph{Decoding.}
Training rollouts use temperature $1.0$, top-$p=1.0$, no top-$k$ truncation, and EOS termination.
For the main results, each setting is evaluated four times using temperature 0.4, top-$p=1.0$, and one attempt per task. Each trained setting uses its final checkpoint at iteration 200. Vanilla uses the untrained base model.
PACE Search entries report means over four evaluations and sample standard deviations.
Only the actor is used, without a skill bank, reflection, hints, analyzer, teacher context, or correction by a reward model.
ALFWorld ablations report success over the Seen and Unseen splits.
All ablations use ten warmup iterations with full rollouts and evaluation at iteration 200. Appendix~\ref{app:pace_statistics} specifies the aggregation.

\begin{table}[t]
\centering
\small
\begin{tabular}{@{}p{0.61\columnwidth}r@{}}
\toprule
Setting & Value \\
\midrule
Learning rate & $10^{-6}$ \\
PPO minibatch size & 256 \\
PPO microbatch per GPU & 8 \\
PPO epochs & 1 \\
PPO clipping ratio & 0.2 \\
Dual-clipping constant & 3.0 \\
Skill advantage coefficient $\alpha_{\mathrm{skill}}$ & 0.001 \\
Low-variance KL coefficient $\beta_{\mathrm{KL}}$ & 0.01 \\
Entropy coefficient & 0 \\
Penalty for invalid actions $\eta_{\mathrm{inv}}$ & 0.1 \\
Gradient clipping & 2.0 \\
Maximum prompt / response tokens & 2,048 / 512 \\
Maximum environment steps & 30 \\
\bottomrule
\end{tabular}
\caption{ALFWorld generation and optimization settings.}
\label{tab:pace_settings}
\end{table}

Evaluation uses 140 Seen and 134 Unseen tasks without skill guidance.
Combined micro success pools all 274 tasks, whereas Combined macro averages the six success rates by task type equally.
All trained methods use the fixed checkpoint at iteration 200 for the main results.
The ablations also use the checkpoint at iteration 200.
The common checkpoint reporting rule is detailed below.

\paragraph{Search datasets.}
The seven evaluation datasets are Natural Questions \citep{kwiatkowski2019natural}, TriviaQA \citep{joshi2017triviaqa}, PopQA \citep{mallen2023not}, HotpotQA \citep{yang2018hotpotqa}, 2WikiMultiHopQA \citep{ho2020constructing}, MuSiQue \citep{trivedi2022musique}, and Bamboogle \citep{press2023measuring}.
Their per-dataset accuracies and macro Avg are retained in Table~\ref{tab:pace_baselines}.

\paragraph{Evaluation statistics.}
Each evaluation repetition covers the same 274 ALFWorld tasks, 128 WebShop tasks, or 51,713 Search-based QA questions within its benchmark.
Every reported Search-based QA evaluation across four evaluations for Skill-SD and LESS completed without retrieval errors.
Each metric is computed separately for each complete evaluation, then summarized by its mean and sample standard deviation across the four repetitions, with denominator $4-1$ for the standard deviation.
For macro averages, the mean across task types or QA datasets for each repetition is computed before aggregating across repetitions.
The deviations are not standard errors or confidence intervals and do not quantify variation across independently trained models.
Qwen3-1.7B and Qwen3-4B Search-based QA report summary statistics over four evaluations.

\subsection{Environment Adapters and Configuration}
\label{app:pace_environment_adapters}

\begin{table}[t]
\centering\small
\begin{tabular}{@{}lrrr@{}}
\toprule
Setting & ALFWorld & WebShop & Search-based QA \\
\midrule
Training iterations & 200 & 200 & 200 \\
Groups per iteration $B$ & 32 & 32 & 128 \\
Rollouts per group $K$ & 8 & 8 & 8 \\
Warmup iterations with full rollouts & 10 & 10 & 10 \\
Progress-ranked cap $M_{\mathrm{rank}}$ & 6 & 6 & 12 \\
Random cap $M_{\mathrm{rand}}$ & 2 & 2 & 4 \\
Maximum partial groups $M$ & 8 & 8 & 16 \\
Maximum partial group fraction & 25\% & 25\% & 12.5\% \\
Maximum interaction actions/turns & 30 & 15 & 4 \\
Minimum remaining actions for admission & 6 & 3 & 1 \\
Recent history length & 5 & 2 & 4 \\
\bottomrule
\end{tabular}
\caption{Environment and scheduling configuration. Allocation within categories with positive progress starts at iteration 11. Each selected category supplies one case and one local group. Unused local capacity becomes full groups.}
\label{tab:pace_environment_settings}
\end{table}

\paragraph{Remaining action budget and canonical buckets.}
Let $t_i$ be the zero-based index of the diagnosed error action and $T_{\mathrm{env}}$ the episode action limit.
The replay prefix contains only actions preceding $t_i$. Fresh continuation begins before the diagnosed action.
The remaining budget is $R_i=T_{\mathrm{env}}-t_i$, and admission requires $R_i\ge R_{\min}^{\mathrm{env}}$ using Table~\ref{tab:pace_environment_settings}.
Replayed actions count toward the original episode limit rather than granting a new full horizon.
Buckets are $b=(q,e)$, combining the native task type with the shared canonical error label.
Labels outside this taxonomy map to \textnormal{other}. \textnormal{none} does not create an error bucket.
The reported runs use this shared taxonomy, not later environment-specific search or shopping error labels.

\paragraph{ALFWorld.}
The task category $q$ is one of the six task types and $e$ is one of the fixed diagnostic labels above.
A case is identified by its gamefile and action history preceding the error.
Restoration resets the same task and replays those actions to recover the observation and remaining action budget before the error, from which the policy generates a fresh continuation.
The ALFWorld adapter requires six remaining actions and allows at most four local groups per task type.

\paragraph{WebShop.}
PACE uses $B=32$, a horizon of 15 actions, and two recent interaction steps.
The task type $q$ is the native goal category: grocery, garden, fashion, electronics, or beauty.
The stable task identifier is \textnormal{webshop\_session:<goal\_id>}.
Restoration resets the same goal/session and executes the stored native search and click actions in order, without serializing a webpage object.
The restored page observation has session and instruction headers removed and whitespace normalized before comparison with the saved anchor observation.
The replayed observations and actions rebuild the native interaction memory. The policy receives the two most recent steps, the current page, and admissible actions.
The replayed actions are included in the original limit of 15 actions, and admission requires at least three actions remaining at the fork.

\paragraph{Search-based QA.}
Training uses a fixed subset of 19,200 questions, separate from the evaluation set of 51,713 questions.
The task type $q$ is the training record's data source, NQ or HotpotQA, and its stable identifier is\allowbreak\ \textnormal{search\_row:\allowbreak<row\_index>}.
The two task types and nine error labels excluding \textnormal{none} define at most 18 buckets. Search selects up to 12 eligible buckets by progress and four from the remaining eligible set, with one local group per selected bucket. Thus, at most 16 of the 128 groups are local. Fewer eligible buckets leave additional groups for full rollouts.
Retrieval uses a frozen corpus, encoder, and FAISS index, returning the top three passages for each search.
The horizon of four turns and history of four steps apply independently of the group budget $B=128$.
Restoration resets the same question with its recorded ground truth, data source, and limit of four turns, then executes the saved native prefix actions through the frozen retrieval service rather than injecting cached passages.
The normalized fork observation must match the saved observation.
The actual pairs of actions and passages rebuild search memory. The policy sees the original question and at most four recent interaction steps, without an extra memory module for retrieval or skills.
Admission requires at least one remaining turn.

\paragraph{Restoration failure protection.}
An action exception, termination before the fork, or observation mismatch triggers a reset to the same task's initial state, clears replay history, and marks the record as \textnormal{replay\_failed\_full\_fallback}.
If any of the eight replicas associated with one partial state fails, the entire group's response/loss masks are zeroed, excluding it from both PPO and KL and preventing a mixture of full-start and restored continuations in one training group.

\subsection{Reporting the Final Checkpoint}
\label{app:pace_checkpoints}

For Qwen3-1.7B and Qwen3-4B on all three benchmarks, we report every trained method at the final checkpoint after 200 training iterations, including PACE and all trained baselines.
Vanilla is the untrained base model at iteration 0.
All four evaluations use the same checkpoint within each setting. All task subsets and metrics for that setting use it as well.
Intermediate checkpoints may be saved for training diagnostics, but are not candidates for the final reported score.
For LESS, the endpoint is the final checkpoint after its SFT stage of 200 iterations, with LoRA merged into the base model before evaluation.

The main results use these endpoints.

\subsection{Evaluation Aggregation}
\label{app:pace_statistics}

\paragraph{Main results.}
Every trained method is evaluated at iteration 200. The four evaluations use the same checkpoint within each setting.
For ALFWorld, let $y_{i,s}\in\{0,1\}$ denote success on task $i$ in evaluation repetition $s$.
The success rate for that repetition is
\begin{equation}
 S_s=\frac{100}{274}\sum_{i=1}^{274}y_{i,s}.
\end{equation}
Table~\ref{tab:pace_baselines} reports the mean and sample standard deviation of the four rates:
\begin{equation}
 \bar S=\frac{1}{4}\sum_{s=0}^{3}S_s,\qquad
 \sigma_S=\sqrt{\frac{1}{3}\sum_{s=0}^{3}(S_s-\bar S)^2}.
\end{equation}
For Search, each repetition's Avg is first computed as the equally weighted mean of its seven dataset accuracies. The four resulting averages are then summarized in the same way.
WebShop score and success are also computed separately for each repetition before aggregation.

\paragraph{Ablation aggregation.}
ALFWorld ablations report Combined micro success over 274 tasks. Ablation tables present point estimates.
All differences are computed before rounding.
Let $S_{ab}$ denote percentage success within the common positive progress set, where $a=1$ enables progress ranking and $b=1$ enables case selection by priority.
The equivalent success counts for $S_{00}$, $S_{10}$, $S_{01}$, and $S_{11}$ are 242, 243, 241, and 254.
The interaction contrast is
\begin{equation}
 \begin{aligned}
 \mathcal I&=(S_{11}-S_{10})-(S_{01}-S_{00})\\
 &=\frac{100}{274}\bigl[(254-243)-(241-242)\bigr]\\
 &\approx4.38\text{ percentage points}.
 \end{aligned}
\end{equation}
This contrast describes the evaluated runs. It has no uncertainty estimate across independent training repetitions.
In Table~\ref{tab:pace_components}, removing $D$ sets $\lambda_D=0$ while retaining $\lambda_C=\lambda_H=1$ and incidence weighting.
The corresponding success rate is 91.24\%.
All enabled case priority terms retain coefficient one in the remaining component comparisons.

\subsection{Optimization Details}
\label{app:pace_optimization_details}

\paragraph{Response rows and masks.}
An environment decision contributes one response row $u$, containing newly generated reasoning and action tokens.
Trajectories are flattened into these rows for action steps for advantage construction.
For row $u$ from trajectory $(g,j)$, the scalar score is
\begin{equation}
 q_u=R_{g,j}-0.1\,I_u,
\end{equation}
where $I_u$ indicates an invalid action at row $u$.
The episode reward and penalty for invalid actions are placed at the row's final valid response token before this scalar score is computed.
The group baseline is
\begin{equation}
 \bar q_g=\frac{1}{|\mathcal U_g|}\sum_{u\in\mathcal U_g}q_u,
\end{equation}
where $\mathcal U_g$ contains the group's flattened rows for action steps, including replicated rows.
It is not a mean that weights trajectories equally and can depend on trajectory lengths and nonuniform row replication.
Outcome advantages subtract this mean without division by the group standard deviation.
The configured $\gamma=0.95$ does not affect the final advantages used here.

$M_{u,t}$ includes all valid tokens of the new response, including reasoning tokens, action tokens, and their generated formatting.
With the option for multiple rollout turns disabled, it is the response segment of the attention mask, including a valid EOS token if present.
Prompt tokens, environment observations, historical replay prefixes, teacher skill text, probe tokens, and token padding receive no policy loss.
A failed replica replay zeros the masks of all rows from the associated local group.
The same response mask governs both PPO and KL.
Rows for action steps are randomly replicated to a multiple of 128 for distributed scoring and training.
These rows retain their response masks and participate in training. Replication alone does not zero a row.
Thus, the token reduction counts these physical rows, including their replicated valid tokens.

\paragraph{Skill routing and score processing.}
A valid step skill takes precedence for its response row. Otherwise, the episode skill is used.
Both successful and failed trajectories are analyzed.
If the judge call or analysis fails, or no valid episode skill is returned, the entire trajectory receives zero skill distillation advantage.
The two teacher contexts are never added as separate advantages for the same row.
The frozen rollout policy scores identical response tokens with and without the selected skill.
The gradient through the raw difference in log probabilities is stopped, and the difference is multiplied by $0.001$, without normalization or clipping.
The skill distillation advantage is added without additional group centering to the centered outcome advantage. The local incidence weight multiplies the entire sum.
Student optimization always uses the original prompt without skills.
Skills enter PPO through the detached advantage, not through an additional imitation or distillation loss.

\paragraph{Dual-clipped PPO.}
Let
\begin{equation}
 \rho_{u,t}=
 \frac{\pi_\theta(a_{u,t}\mid x_u,a_{u,<t})}
 {\pi_{\mathrm{old}}(a_{u,t}\mid x_u,a_{u,<t})},
 \qquad \epsilon=0.2.
\end{equation}
Define the standard clipped loss for the already weighted advantage:
\begin{equation}
 \begin{aligned}
 \ell^{\mathrm{clip}}_{u,t}
 =\max\bigl\{&
 -\widehat A_{u,t}\rho_{u,t},\\
 &-\widehat A_{u,t}
 \operatorname{clip}(\rho_{u,t},1-\epsilon,1+\epsilon)
 \bigr\}.
 \end{aligned}
\end{equation}
With dual-clipping constant $c_{\mathrm{dual}}=3.0$, the loss is
\begin{equation}
 \ell^{\mathrm{PPO}}_{u,t}
 =\min\{\ell^{\mathrm{clip}}_{u,t},-c_{\mathrm{dual}}\widehat A_{u,t}\}
 \label{eq:pace_dual_clip}
\end{equation}
when $\widehat A_{u,t}<0$, and equals $\ell^{\mathrm{clip}}_{u,t}$ otherwise.

\paragraph{KL and microbatch reduction.}
The reference policy $\pi_{\mathrm{ref}}$ is frozen at RL initialization and remains fixed across iterations, whereas $\pi_{\mathrm{old}}$ is the rollout policy at the start of each iteration.
For the fixed reference policy $\pi_{\mathrm{ref}}$, write
\begin{equation}
 d_{u,t}=
 \log\frac{\pi_\theta(a_{u,t}\mid x_u,a_{u,<t})}
 {\pi_{\mathrm{ref}}(a_{u,t}\mid x_u,a_{u,<t})}.
\end{equation}
The implemented low-variance KL penalty is
\begin{equation}
 \ell^{\mathrm{KL}}_{u,t}
 =\operatorname{clip}\bigl(\exp(-d_{u,t})+d_{u,t}-1,-10,10\bigr).
\end{equation}
KL is not added to rewards or advantages.
For microbatch $\mathcal M$, the objective is
\begin{equation}
 \mathcal L_{\mathcal M}=
 \frac{\sum_{u\in\mathcal M,t}M_{u,t}
  \bigl(\ell^{\mathrm{PPO}}_{u,t}
        +0.01\,\ell^{\mathrm{KL}}_{u,t}\bigr)}
 {\sum_{u\in\mathcal M,t}M_{u,t}}.
 \label{eq:pace_microbatch_loss}
\end{equation}
The incidence weight is already included in $\widehat A$ and is not reapplied to KL.
Each global PPO minibatch has 256 rows, distributed over eight GPUs as 32 rows per GPU.
Each GPU processes four microbatches of eight rows, backpropagating each $\mathcal L_{\mathcal M}/4$ before gradient synchronization and an optimizer step.
The implementation therefore averages microbatch token means. It is not a single token mean over all 256 rows when microbatch token counts differ.
Nor is it a mean of trajectory or group means: a longer valid response contributes more tokens within its microbatch.
We use one PPO epoch and clip the gradient norm at 2.0.
No entropy bonus is added.

\subsection{Query Budget Accounting}
\label{app:pace_query_budget}

We define the query budget as the cumulative number of \emph{full query group launches}, not the number of distinct task identifiers.
A repeated full query counts again, whereas its $K$ replicas belong to one launch.
Let $F_k^{\mathrm{launch}}$ count actual full-start group launches at iteration $k$, including any launches produced by restoration fallback in addition to the scheduled full groups. For $T$ training iterations, the budget is
\begin{equation}
 Q_{\mathrm{full}}(T)=\sum_{k=1}^{T} F_k^{\mathrm{launch}}.
 \label{eq:pace_query_budget}
\end{equation}
Counting includes all full query launches during warmup and pool construction, as well as launches that fill scheduling shortfalls.
For $B=32$, ten iterations with full rollouts only followed by 190 iterations with all eight local slots filled would allocate 4,880 full groups and 1,520 partial groups.
For Search with $B=128$, ten full warmup iterations followed by 190 iterations with all 16 local slots filled would allocate $10\times128+190\times112=22{,}560$ full groups and $190\times16=3{,}040$ partial groups.
These are conditional quota counts, not measurements verified from logs. Actual query usage must be obtained from recorded launches, including full groups that replace unfilled local slots.
This query budget is distinct from total training cost: partial rollouts also require prefix execution, case scoring, probes, continuation generation, and skill feedback.

\section{Baseline Implementation}
\label{app:baseline_implementation}

The baselines below are adaptations to agent interactions over multiple turns, using native observations and actions. Final evaluation uses only the actor.
Skill or oracle information used during training is removed from evaluation prompts.
Nominal training iterations and group counts do not account for all computation specific to each method.

\paragraph{PCL.}
At each iteration, an independent value model with a regression head scores roughly four times the required number of candidate training queries.
It selects queries closest to the target success probability under the current policy. Their eight fresh rollouts provide both policy training and online targets for the value model.
Value inputs contain only the initial task text, not walkthroughs, answers, or test information.
Value scoring and training are additional costs.

\paragraph{DIEM.}
Responses across multiple turns are grouped by episode and query, counting terminal reward once.
A fixed signed count-sketch approximates policy gradient directions and measures alignment with the batch consensus.
Nonnegative weights scale the public outcome advantage, shared within query groups, without changing task sampling, environment rewards, or the PPO optimizer.
Setting all weights to one recovers the underlying training objective.

\paragraph{Skill-SD.}
A summarizer extracts success analyses, error analyses, and reusable workflows from completed training trajectories.
Stable task identities and explicit train/test filters prevent evaluation tasks from entering the skill bank.
The adaptation retains skill selection and update logic while supplying the selected skill to the teacher branch during training. Student rollouts and final evaluation use native prompts.
Summarization and teacher scoring are additional costs.

\paragraph{PivotRL.}
The frozen initial policy first samples a large offline set of full trajectories on the training tasks.
The same diagnostic model used by PACE identifies the critical erroneous step in each failed trajectory, and the preceding contexts form a fixed pivot set.
During training, partial rollouts start from pivots sampled uniformly from this set and are optimized with outcome rewards, without online pool refresh, progress-based scheduling, case priority, skill feedback, or incidence weighting.
The actor remains conditioned on its native prompt for final evaluation.

\paragraph{SkillRise.}
Fixed groups of training tasks follow the sequence of solving, curating, and advancing.
The adaptation retains the original advantages, step/trajectory discounts, and the branch for curation loss, while aligning response limits and action formats with each environment.
Repeated solves and curation add interactions and model calls beyond those described by nominal iteration counts.
Evaluation bypasses the group manager and curated memory and uses the common interface with only the actor.

\paragraph{LESS.}
Table~\ref{tab:less_implementation} summarizes the LESS adaptation.
Selection is performed once before final SFT, separately for each model size, using development targets disjoint from the candidate pool and final test data.
LESS does not perform online RL, and its budget for environment interaction is not matched to that of the RL baselines.

For ALFWorld, the candidate pool contains all 3,553 games from \textnormal{train}, and the development targets use 200 additional games from the separate \textnormal{valid\_train} split.
Data construction requires these exact counts and uses each task directory relative to its split root as the canonical task identifier.
Any intersection between candidate and development identifiers aborts data generation before warmup or gradient matching.
This enforces disjoint task identifiers without semantic deduplication.
The 140 \textnormal{valid\_seen} and 134 \textnormal{valid\_unseen} evaluation games do not participate in selection.
Every expert action must be admissible in the original environment, and every replay must finish successfully before the data are accepted.

\begin{table}[t]
\centering
\small
\begin{tabular}{@{}p{0.20\textwidth}p{0.76\textwidth}@{}}
\toprule
Setting & LESS implementation \\
\midrule
ALFWorld data & 21,335 expert action rows from 3,553 training games. Select 1,066 rows. Development targets: 1,194 action rows from 200 games in the valid\_train development split, grouped by six task types. Final Seen and Unseen tasks are excluded from selection. \\
Search-based QA data & 19,200 question and answer rows. Select 960 rows. Development targets: 100 NQ and 100 HotpotQA examples outside the candidate pool, drawn from training data. These targets cover two of the seven evaluation sources. No search trajectories are used. \\
WebShop data & Goal IDs 826 to 6909 yield 28,800 expert action rows from 5,680 successful trajectories. Select 1,440 rows. Development IDs 500 to 825 yield 1,535 rows from 301 successful tasks. Evaluation uses 128 fixed tasks from IDs 0 to 499. \\
\midrule
Selection setup & For each of Qwen3-1.7B and Qwen3-4B, use four LoRA warmup epochs on a random 5\% subset, one checkpoint per epoch, and official LESS matching to select the top 5\% once. \\
Gradient features & Adam-preconditioned training gradients and SGD development gradients, projected to 8,192 dimensions and normalized per example. \\
LoRA & Rank 128, alpha 512, dropout 0.1, applied to query, key, value, and output attention projections. \\
Optimization & AdamW with learning rate $2\times10^{-5}$ and zero weight decay. Use a linear schedule with warmup ratio 0.03 for 200 final SFT training iterations. \\
Batch and precision & Global batch 32 for ALFWorld and WebShop, 128 for Search-based QA. Eight GPUs, one example per GPU microbatch, bf16, and gradient checkpointing. \\
Encoding and loss & Qwen3 chat template with built-in thinking disabled. Maximum prompt/target lengths 4,096/512 tokens. Cross-entropy is applied only to assistant action or answer targets. Prompt and prefix tokens are masked. \\
Evaluation & Use the final checkpoint at training iteration 200. Merge LoRA into the base model and evaluate the actor without skills, reflection, or teacher guidance. \\
\bottomrule
\end{tabular}
\caption{LESS data splits and implementation settings. ALFWorld and WebShop action examples come from legally executed, successful expert trajectories. QA examples provide verified answers. LESS uses supervised training rather than online RL.}
\label{tab:less_implementation}
\end{table}

\section{Complete Benchmark Results}
\label{app:pace_full_results}
\label{app:pace_1p7b}
Tables~\ref{tab:pace_baselines_1p7b} and~\ref{tab:pace_baselines_4b} report the complete Qwen3-1.7B and Qwen3-4B results, including sample standard deviations, under the protocol in Section~\ref{sec:evaluation_setup}.

\begin{table}[t!]
\centering
\begingroup
\renewcommand{\pacemeanstd}[2]{\shortstack{#1\\{\fontsize{7}{8}\selectfont\color{black!85}$\pm$#2}}}
\renewcommand{\pacemeanonly}[1]{\shortstack{#1\\{\fontsize{7}{8}\selectfont\phantom{$\pm$0.00}}}}
\fontsize{7}{8}\selectfont
\setlength{\tabcolsep}{1.4pt}
\renewcommand{\arraystretch}{1.1}
\resizebox{0.96\textwidth}{!}{%
\begin{tabular}{@{}l*{18}{c}@{}}
\toprule
& \multicolumn{7}{c}{\textbf{ALFWorld}} & \multicolumn{8}{c}{\textbf{Search-based QA}} & \multicolumn{2}{c}{\textbf{WebShop}} & \textbf{Overall} \\
\cmidrule(lr){2-8}\cmidrule(lr){9-16}\cmidrule(lr){17-18}\cmidrule(lr){19-19}
\textbf{Method} & Pick & Look & Clean & Heat & Cool & Pick2 & \textbf{Avg} & NQ & Triv & Pop & Hotp & 2Wiki & MuS & Bam & \textbf{Avg} & Score & Succ. & \textbf{Avg} \\
\midrule
\rowcolor{PACEModel}\multicolumn{19}{l}{\textbf{\textit{Qwen3-1.7B}}} \\
\raisebox{3pt}{Vanilla} & \pacemeanstd{15.25}{4.79} & \pacemeanstd{19.35}{2.63} & \pacemeanstd{3.45}{0.00} & \pacemeanstd{0.00}{0.00} & \pacemeanstd{2.17}{0.00} & \pacemeanstd{2.44}{0.00} & \pacemeanstd{6.93}{0.79} & \pacemeanstd{29.72}{0.13} & \pacemeanstd{47.64}{0.17} & \pacemeanstd{35.41}{0.30} & \pacemeanstd{23.78}{0.40} & \pacemeanstd{19.67}{0.34} & \pacemeanstd{7.20}{0.17} & \pacemeanstd{22.40}{1.52} & \pacemeanstd{26.55}{0.37} & \pacemeanstd{42.64}{2.43} & \pacemeanstd{3.91}{0.64} & \pacemeanonly{18.92} \\
\raisebox{3pt}{OPSD} & \pacemeanstd{19.49}{2.19} & \pacemeanstd{25.81}{3.72} & \pacemeanstd{3.02}{2.59} & \pacemeanstd{1.92}{2.45} & \pacemeanstd{0.54}{1.09} & \pacemeanstd{2.44}{0.00} & \pacemeanstd{8.49}{1.31} & \pacemeanstd{31.08}{0.14} & \pacemeanstd{49.84}{0.21} & \pacemeanstd{34.91}{0.35} & \pacemeanstd{24.98}{0.45} & \pacemeanstd{21.10}{0.39} & \pacemeanstd{6.87}{0.18} & \pacemeanstd{17.60}{1.45} & \pacemeanstd{26.63}{0.39} & \pacemeanstd{45.31}{1.92} & \pacemeanstd{4.69}{1.69} & \pacemeanonly{20.04} \\
\raisebox{3pt}{GRPO} & \pacemeanstd{52.54}{1.96} & \pacemeanstd{29.84}{4.06} & \pacemeanstd{34.91}{2.59} & \pacemeanstd{46.15}{2.09} & \pacemeanstd{40.76}{6.24} & \pacemeanstd{22.56}{5.03} & \pacemeanstd{38.87}{0.87} & \pacemeanstd{39.50}{0.18} & \pacemeanstd{58.73}{0.34} & \pacemeanstd{43.72}{0.57} & \pacemeanstd{34.72}{0.72} & \pacemeanstd{29.09}{0.49} & \pacemeanstd{10.80}{0.28} & \pacemeanstd{31.20}{2.38} & \pacemeanstd{35.39}{0.61} & \pacemeanstd{57.24}{1.67} & \pacemeanstd{40.23}{2.89} & \pacemeanonly{41.00} \\
\raisebox{3pt}{GRPO+OPSD} & \pacemeanstd{56.36}{2.13} & \pacemeanstd{32.26}{3.72} & \pacemeanstd{44.40}{5.70} & \pacemeanstd{49.36}{5.69} & \pacemeanstd{40.22}{4.53} & \pacemeanstd{39.02}{3.45} & \pacemeanstd{44.80}{0.55} & \cellcolor{PACESecond}\pacemeanstd{\underline{42.30}}{0.21} & \cellcolor{PACESecond}\pacemeanstd{\underline{58.96}}{0.29} & \cellcolor{PACESecond}\pacemeanstd{\underline{44.48}}{0.56} & \cellcolor{PACESecond}\pacemeanstd{\underline{35.84}}{0.73} & \cellcolor{PACESecond}\pacemeanstd{\underline{34.67}}{0.57} & \cellcolor{PACESecond}\pacemeanstd{\underline{12.45}}{0.31} & \pacemeanstd{31.20}{2.20} & \cellcolor{PACESecond}\pacemeanstd{\underline{37.13}}{0.60} & \pacemeanstd{62.17}{2.74} & \pacemeanstd{43.75}{4.08} & \pacemeanonly{44.96} \\
\raisebox{3pt}{LESS} & \pacemeanstd{24.15}{3.49} & \pacemeanstd{24.19}{4.16} & \pacemeanstd{24.57}{1.65} & \pacemeanstd{33.33}{2.09} & \pacemeanstd{8.15}{4.12} & \pacemeanstd{8.54}{2.44} & \pacemeanstd{20.53}{1.92} & \pacemeanstd{6.76}{0.08} & \pacemeanstd{16.74}{0.25} & \pacemeanstd{10.71}{0.08} & \pacemeanstd{11.71}{0.12} & \pacemeanstd{24.27}{0.04} & \pacemeanstd{1.35}{0.09} & \pacemeanstd{3.80}{1.01} & \pacemeanstd{10.76}{0.21} & \pacemeanstd{36.74}{1.65} & \pacemeanstd{2.15}{0.39} & \pacemeanonly{16.91} \\
\raisebox{3pt}{PCL} & \pacemeanstd{43.64}{6.97} & \pacemeanstd{35.48}{2.63} & \pacemeanstd{28.88}{7.89} & \pacemeanstd{29.49}{1.48} & \pacemeanstd{20.11}{5.99} & \pacemeanstd{32.32}{6.10} & \pacemeanstd{31.93}{1.59} & \pacemeanstd{41.05}{0.22} & \pacemeanstd{58.07}{0.31} & \pacemeanstd{41.61}{0.56} & \pacemeanstd{35.12}{0.75} & \pacemeanstd{32.35}{0.51} & \pacemeanstd{11.05}{0.26} & \pacemeanstd{29.60}{2.69} & \pacemeanstd{35.55}{0.66} & \pacemeanstd{69.10}{3.57} & \pacemeanstd{41.99}{1.85} & \pacemeanonly{41.01} \\
\raisebox{3pt}{DIEM} & \pacemeanstd{44.07}{3.09} & \pacemeanstd{28.23}{3.09} & \pacemeanstd{14.22}{5.52} & \pacemeanstd{28.21}{2.09} & \pacemeanstd{19.57}{2.51} & \pacemeanstd{4.88}{1.99} & \pacemeanstd{23.72}{0.52} & \pacemeanstd{41.77}{0.23} & \pacemeanstd{57.08}{0.31} & \pacemeanstd{41.44}{0.61} & \pacemeanstd{35.08}{0.75} & \pacemeanstd{31.94}{0.51} & \pacemeanstd{12.21}{0.32} & \cellcolor{PACEBest}\pacemeanstd{\textbf{36.00}}{2.12} & \pacemeanstd{36.50}{0.59} & \pacemeanstd{49.71}{3.80} & \pacemeanstd{28.71}{3.63} & \pacemeanonly{33.14} \\
\raisebox{3pt}{Skill-SD} & \cellcolor{PACESecond}\pacemeanstd{\underline{81.78}}{2.54} & \cellcolor{PACESecond}\pacemeanstd{\underline{78.23}}{9.27} & \pacemeanstd{75.86}{3.72} & \cellcolor{PACESecond}\pacemeanstd{\underline{76.28}}{2.45} & \pacemeanstd{72.83}{2.81} & \cellcolor{PACEBest}\pacemeanstd{\textbf{59.15}}{8.06} & \pacemeanstd{74.45}{1.55} & \pacemeanstd{41.78}{0.20} & \pacemeanstd{56.77}{0.33} & \pacemeanstd{43.32}{0.55} & \pacemeanstd{33.88}{0.66} & \pacemeanstd{31.28}{0.54} & \pacemeanstd{11.03}{0.28} & \pacemeanstd{28.20}{2.39} & \pacemeanstd{35.18}{0.61} & \pacemeanstd{66.55}{1.90} & \pacemeanstd{49.02}{1.95} & \cellcolor{PACESecond}\pacemeanonly{\underline{55.81}} \\
\raisebox{3pt}{PivotRL} & \pacemeanstd{60.59}{6.55} & \pacemeanstd{39.52}{6.11} & \pacemeanstd{42.67}{8.72} & \pacemeanstd{49.36}{2.45} & \pacemeanstd{50.00}{5.02} & \pacemeanstd{14.02}{10.98} & \pacemeanstd{44.07}{6.11} & \pacemeanstd{41.36}{0.22} & \pacemeanstd{57.19}{0.34} & \pacemeanstd{42.50}{0.61} & \pacemeanstd{33.57}{0.67} & \pacemeanstd{31.88}{0.49} & \pacemeanstd{9.97}{0.29} & \pacemeanstd{25.60}{2.71} & \pacemeanstd{34.58}{0.66} & \pacemeanstd{67.07}{2.11} & \pacemeanstd{43.75}{2.30} & \pacemeanonly{44.69} \\
\raisebox{3pt}{OPID} & \pacemeanstd{63.14}{3.49} & \pacemeanstd{39.52}{4.06} & \pacemeanstd{44.83}{2.82} & \pacemeanstd{53.85}{8.11} & \pacemeanstd{46.74}{4.16} & \pacemeanstd{34.15}{6.30} & \pacemeanstd{48.18}{0.89} & \pacemeanstd{41.19}{0.18} & \pacemeanstd{56.66}{0.38} & \pacemeanstd{42.00}{0.50} & \pacemeanstd{32.09}{0.68} & \pacemeanstd{30.01}{0.56} & \pacemeanstd{10.67}{0.28} & \pacemeanstd{23.20}{2.43} & \pacemeanstd{33.69}{0.62} & \cellcolor{PACESecond}\pacemeanstd{\underline{75.04}}{3.59} & \cellcolor{PACEBest}\pacemeanstd{\textbf{57.81}}{2.30} & \pacemeanonly{49.43} \\
\raisebox{3pt}{SkillRise} & \pacemeanstd{73.31}{2.54} & \cellcolor{PACEBest}\pacemeanstd{\textbf{81.45}}{3.09} & \cellcolor{PACESecond}\pacemeanstd{\underline{84.05}}{0.86} & \pacemeanstd{75.64}{3.31} & \cellcolor{PACEBest}\pacemeanstd{\textbf{83.15}}{3.71} & \cellcolor{PACESecond}\pacemeanstd{\underline{56.71}}{4.17} & \cellcolor{PACESecond}\pacemeanstd{\underline{76.00}}{1.47} & \pacemeanstd{34.99}{0.16} & \pacemeanstd{47.43}{0.32} & \pacemeanstd{27.75}{0.44} & \pacemeanstd{25.02}{0.50} & \pacemeanstd{27.89}{0.43} & \pacemeanstd{5.71}{0.21} & \pacemeanstd{16.00}{2.08} & \pacemeanstd{26.40}{0.51} & \pacemeanstd{27.21}{2.27} & \pacemeanstd{23.44}{2.12} & \pacemeanonly{42.58} \\
\midrule
\raisebox{3pt}{\textbf{PACE}} & \cellcolor{PACEBest}\pacemeanstd{\textbf{83.05}}{1.38} & \pacemeanstd{70.97}{10.54} & \cellcolor{PACEBest}\pacemeanstd{\textbf{86.21}}{3.15} & \cellcolor{PACEBest}\pacemeanstd{\textbf{83.97}}{1.28} & \cellcolor{PACESecond}\pacemeanstd{\underline{77.17}}{3.77} & \pacemeanstd{52.44}{3.15} & \cellcolor{PACEBest}\pacemeanstd{\textbf{76.92}}{2.54} & \cellcolor{PACEBest}\pacemeanstd{\textbf{45.35}}{0.23} & \cellcolor{PACEBest}\pacemeanstd{\textbf{60.24}}{0.36} & \cellcolor{PACEBest}\pacemeanstd{\textbf{45.74}}{0.48} & \cellcolor{PACEBest}\pacemeanstd{\textbf{39.10}}{0.57} & \cellcolor{PACEBest}\pacemeanstd{\textbf{36.78}}{0.52} & \cellcolor{PACEBest}\pacemeanstd{\textbf{13.65}}{0.25} & \cellcolor{PACESecond}\pacemeanstd{\underline{34.40}}{2.45} & \cellcolor{PACEBest}\pacemeanstd{\textbf{39.32}}{0.60} & \cellcolor{PACEBest}\pacemeanstd{\textbf{76.91}}{2.31} & \cellcolor{PACESecond}\pacemeanstd{\underline{53.91}}{3.19} & \cellcolor{PACEBest}\pacemeanonly{\textbf{60.55}} \\
\bottomrule
\end{tabular}
}
\endgroup
\caption{\textbf{Qwen3-1.7B performance on ALFWorld, Search-based QA, and WebShop.} We report success rate, answer accuracy, and task score and success rate, respectively. All metrics are percentages. We evaluate each method four times and report the mean and sample standard deviation. Overall Avg equally weights the three benchmarks. \textbf{Bold} and \underline{underlined} values indicate the best and second best results within the model.}
\label{tab:pace_baselines_1p7b}
\end{table}

\begin{table}[t!]
\centering
\begingroup
\renewcommand{\pacemeanstd}[2]{\shortstack{#1\\{\fontsize{7}{8}\selectfont\color{black!85}$\pm$#2}}}
\renewcommand{\pacemeanonly}[1]{\shortstack{#1\\{\fontsize{7}{8}\selectfont\phantom{$\pm$0.00}}}}
\fontsize{7}{8}\selectfont
\setlength{\tabcolsep}{1.4pt}
\renewcommand{\arraystretch}{1.1}
\resizebox{\textwidth}{!}{%
\begin{tabular}{@{}l*{18}{c}@{}}
\toprule
& \multicolumn{7}{c}{\textbf{ALFWorld}} & \multicolumn{8}{c}{\textbf{Search-based QA}} & \multicolumn{2}{c}{\textbf{WebShop}} & \textbf{Overall} \\
\cmidrule(lr){2-8}\cmidrule(lr){9-16}\cmidrule(lr){17-18}\cmidrule(lr){19-19}
\textbf{Method} & Pick & Look & Clean & Heat & Cool & Pick2 & \textbf{Avg} & NQ & Triv & Pop & Hotp & 2Wiki & MuS & Bam & \textbf{Avg} & Score & Succ. & \textbf{Avg} \\
\midrule
\rowcolor{PACEModel}\multicolumn{19}{l}{\textbf{\textit{Qwen3-4B}}} \\
\raisebox{3pt}{Vanilla} & \pacemeanstd{61.44}{6.97} & \pacemeanstd{28.23}{9.27} & \pacemeanstd{23.28}{2.99} & \pacemeanstd{22.44}{4.38} & \pacemeanstd{13.04}{3.97} & \pacemeanstd{22.56}{2.34} & \pacemeanstd{30.11}{2.71} & \pacemeanstd{28.78}{0.07} & \pacemeanstd{48.77}{0.04} & \pacemeanstd{30.56}{0.09} & \pacemeanstd{26.73}{0.45} & \pacemeanstd{30.14}{0.13} & \pacemeanstd{7.20}{0.08} & \pacemeanstd{22.40}{0.83} & \pacemeanstd{27.80}{0.14} & \pacemeanstd{15.32}{2.17} & \pacemeanstd{1.56}{0.64} & \pacemeanonly{22.12} \\
\raisebox{3pt}{OPSD} & \pacemeanstd{65.68}{2.13} & \pacemeanstd{25.00}{6.65} & \pacemeanstd{23.71}{3.26} & \pacemeanstd{33.33}{10.88} & \pacemeanstd{16.85}{3.71} & \pacemeanstd{23.78}{3.07} & \pacemeanstd{33.12}{1.80} & \pacemeanstd{28.09}{0.10} & \pacemeanstd{47.05}{0.05} & \pacemeanstd{30.03}{0.11} & \pacemeanstd{25.05}{0.44} & \pacemeanstd{29.68}{0.15} & \pacemeanstd{7.16}{0.08} & \pacemeanstd{24.00}{0.85} & \pacemeanstd{27.30}{0.14} & \pacemeanstd{13.22}{0.78} & \pacemeanstd{2.73}{0.45} & \pacemeanonly{22.80} \\
\raisebox{3pt}{GRPO} & \pacemeanstd{88.98}{2.19} & \pacemeanstd{67.74}{7.90} & \pacemeanstd{76.72}{1.00} & \pacemeanstd{73.08}{2.56} & \pacemeanstd{78.26}{3.55} & \pacemeanstd{73.17}{3.45} & \pacemeanstd{77.55}{1.35} & \pacemeanstd{46.54}{0.11} & \pacemeanstd{62.85}{0.07} & \pacemeanstd{43.20}{0.16} & \pacemeanstd{40.27}{0.77} & \pacemeanstd{41.67}{0.26} & \pacemeanstd{14.85}{0.12} & \pacemeanstd{40.80}{1.20} & \pacemeanstd{41.45}{0.21} & \pacemeanstd{76.91}{1.61} & \pacemeanstd{63.87}{0.75} & \pacemeanonly{63.13} \\
\raisebox{3pt}{GRPO+OPSD} & \pacemeanstd{84.75}{1.96} & \pacemeanstd{51.61}{13.17} & \pacemeanstd{56.47}{5.34} & \pacemeanstd{78.21}{6.10} & \pacemeanstd{61.41}{6.49} & \pacemeanstd{56.71}{8.30} & \pacemeanstd{65.97}{5.21} & \pacemeanstd{48.06}{0.12} & \pacemeanstd{63.98}{0.08} & \cellcolor{PACESecond}\pacemeanstd{\underline{47.46}}{0.15} & \pacemeanstd{42.86}{0.70} & \pacemeanstd{44.02}{0.24} & \pacemeanstd{17.13}{0.10} & \pacemeanstd{41.60}{1.45} & \pacemeanstd{43.59}{0.23} & \pacemeanstd{82.40}{0.42} & \pacemeanstd{67.38}{0.98} & \pacemeanonly{61.48} \\
\raisebox{3pt}{LESS} & \pacemeanstd{24.58}{3.25} & \pacemeanstd{18.55}{3.09} & \pacemeanstd{34.91}{2.94} & \pacemeanstd{48.08}{1.28} & \pacemeanstd{37.50}{3.71} & \pacemeanstd{14.02}{5.76} & \pacemeanstd{30.02}{0.81} & \pacemeanstd{13.19}{0.14} & \pacemeanstd{29.27}{0.07} & \pacemeanstd{13.53}{0.06} & \pacemeanstd{15.36}{0.09} & \pacemeanstd{25.94}{0.07} & \pacemeanstd{2.15}{0.15} & \pacemeanstd{4.60}{0.77} & \pacemeanstd{14.86}{0.12} & \pacemeanstd{60.14}{2.66} & \pacemeanstd{24.22}{2.02} & \pacemeanonly{29.02} \\
\raisebox{3pt}{PCL} & \cellcolor{PACESecond}\pacemeanstd{\underline{91.95}}{1.62} & \pacemeanstd{75.81}{6.72} & \pacemeanstd{73.28}{2.99} & \pacemeanstd{76.92}{2.09} & \pacemeanstd{72.28}{2.08} & \pacemeanstd{66.46}{8.30} & \pacemeanstd{76.92}{0.91} & \pacemeanstd{46.59}{0.14} & \pacemeanstd{64.25}{0.07} & \pacemeanstd{45.59}{0.15} & \pacemeanstd{41.38}{0.73} & \pacemeanstd{39.99}{0.26} & \pacemeanstd{16.38}{0.13} & \pacemeanstd{42.40}{1.45} & \pacemeanstd{42.37}{0.24} & \pacemeanstd{80.51}{2.46} & \pacemeanstd{68.16}{2.88} & \pacemeanonly{64.54} \\
\raisebox{3pt}{DIEM} & \pacemeanstd{88.56}{1.62} & \pacemeanstd{67.74}{6.97} & \pacemeanstd{77.16}{2.94} & \pacemeanstd{70.51}{3.31} & \pacemeanstd{64.13}{5.47} & \pacemeanstd{62.80}{5.41} & \pacemeanstd{73.27}{1.67} & \pacemeanstd{46.40}{0.14} & \pacemeanstd{63.34}{0.07} & \pacemeanstd{45.93}{0.15} & \pacemeanstd{42.32}{0.79} & \pacemeanstd{43.55}{0.26} & \pacemeanstd{16.51}{0.14} & \pacemeanstd{42.40}{1.58} & \pacemeanstd{42.92}{0.26} & \pacemeanstd{78.77}{0.93} & \cellcolor{PACESecond}\pacemeanstd{\underline{68.75}}{2.92} & \pacemeanonly{63.32} \\
\raisebox{3pt}{Skill-SD} & \pacemeanstd{90.68}{1.69} & \cellcolor{PACEBest}\pacemeanstd{\textbf{95.16}}{1.86} & \pacemeanstd{83.19}{2.17} & \pacemeanstd{82.05}{4.68} & \pacemeanstd{78.26}{3.55} & \cellcolor{PACESecond}\pacemeanstd{\underline{81.10}}{2.34} & \cellcolor{PACESecond}\pacemeanstd{\underline{84.85}}{0.63} & \pacemeanstd{45.64}{0.13} & \pacemeanstd{62.13}{0.07} & \pacemeanstd{43.99}{0.16} & \pacemeanstd{39.43}{0.70} & \pacemeanstd{39.41}{0.24} & \pacemeanstd{15.44}{0.12} & \pacemeanstd{38.80}{1.39} & \pacemeanstd{40.69}{0.21} & \cellcolor{PACESecond}\pacemeanstd{\underline{83.30}}{2.06} & \pacemeanstd{68.55}{0.75} & \cellcolor{PACESecond}\pacemeanonly{\underline{67.16}} \\
\raisebox{3pt}{PivotRL} & \pacemeanstd{90.68}{3.25} & \pacemeanstd{65.32}{8.06} & \pacemeanstd{81.03}{4.67} & \pacemeanstd{76.92}{3.63} & \cellcolor{PACESecond}\pacemeanstd{\underline{82.07}}{1.09} & \pacemeanstd{69.51}{3.15} & \pacemeanstd{79.20}{1.23} & \pacemeanstd{46.40}{0.15} & \pacemeanstd{63.03}{0.08} & \pacemeanstd{45.43}{0.18} & \pacemeanstd{40.92}{0.76} & \pacemeanstd{43.46}{0.26} & \pacemeanstd{15.52}{0.10} & \pacemeanstd{39.20}{1.32} & \pacemeanstd{41.99}{0.22} & \pacemeanstd{71.01}{2.10} & \pacemeanstd{59.77}{2.43} & \pacemeanonly{62.19} \\
\raisebox{3pt}{OPID} & \pacemeanstd{90.25}{2.54} & \pacemeanstd{81.45}{4.06} & \pacemeanstd{84.48}{2.44} & \pacemeanstd{83.33}{2.56} & \cellcolor{PACESecond}\pacemeanstd{\underline{82.07}}{1.09} & \pacemeanstd{75.00}{2.34} & \pacemeanstd{83.39}{1.13} & \cellcolor{PACESecond}\pacemeanstd{\underline{49.14}}{0.13} & \cellcolor{PACEBest}\pacemeanstd{\textbf{64.76}}{0.08} & \pacemeanstd{43.88}{0.17} & \cellcolor{PACESecond}\pacemeanstd{\underline{45.89}}{0.79} & \cellcolor{PACEBest}\pacemeanstd{\textbf{44.97}}{0.28} & \cellcolor{PACESecond}\pacemeanstd{\underline{18.00}}{0.14} & \cellcolor{PACEBest}\pacemeanstd{\textbf{48.80}}{1.45} & \cellcolor{PACESecond}\pacemeanstd{\underline{45.06}}{0.24} & \pacemeanstd{79.16}{2.77} & \pacemeanstd{62.50}{3.25} & \pacemeanonly{66.43} \\
\raisebox{3pt}{SkillRise} & \pacemeanstd{86.02}{0.85} & \cellcolor{PACESecond}\pacemeanstd{\underline{89.52}}{1.61} & \cellcolor{PACESecond}\pacemeanstd{\underline{87.93}}{0.00} & \cellcolor{PACESecond}\pacemeanstd{\underline{84.62}}{0.00} & \pacemeanstd{77.72}{2.08} & \pacemeanstd{79.27}{1.41} & \pacemeanstd{84.22}{0.75} & \pacemeanstd{44.54}{0.13} & \pacemeanstd{62.04}{0.06} & \pacemeanstd{42.80}{0.15} & \pacemeanstd{39.76}{0.60} & \pacemeanstd{40.87}{0.22} & \pacemeanstd{14.73}{0.10} & \pacemeanstd{34.40}{1.19} & \pacemeanstd{39.88}{0.20} & \pacemeanstd{77.15}{1.54} & \pacemeanstd{67.97}{1.69} & \pacemeanonly{65.55} \\
\midrule
\raisebox{3pt}{\textbf{PACE}} & \cellcolor{PACEBest}\pacemeanstd{\textbf{93.64}}{2.13} & \pacemeanstd{84.68}{4.84} & \cellcolor{PACEBest}\pacemeanstd{\textbf{95.26}}{0.86} & \cellcolor{PACEBest}\pacemeanstd{\textbf{92.95}}{4.38} & \cellcolor{PACEBest}\pacemeanstd{\textbf{94.57}}{1.26} & \cellcolor{PACEBest}\pacemeanstd{\textbf{87.80}}{1.99} & \cellcolor{PACEBest}\pacemeanstd{\textbf{92.15}}{1.28} & \cellcolor{PACEBest}\pacemeanstd{\textbf{57.31}}{0.14} & \cellcolor{PACESecond}\pacemeanstd{\underline{64.74}}{0.08} & \cellcolor{PACEBest}\pacemeanstd{\textbf{57.56}}{0.17} & \cellcolor{PACEBest}\pacemeanstd{\textbf{52.28}}{0.66} & \cellcolor{PACESecond}\pacemeanstd{\underline{44.49}}{0.23} & \cellcolor{PACEBest}\pacemeanstd{\textbf{28.08}}{0.11} & \cellcolor{PACESecond}\pacemeanstd{\underline{44.00}}{0.92} & \cellcolor{PACEBest}\pacemeanstd{\textbf{49.78}}{0.04} & \cellcolor{PACEBest}\pacemeanstd{\textbf{86.19}}{0.75} & \cellcolor{PACEBest}\pacemeanstd{\textbf{72.66}}{0.64} & \cellcolor{PACEBest}\pacemeanonly{\textbf{73.79}} \\
\bottomrule
\end{tabular}
}
\endgroup
\caption{\textbf{Qwen3-4B performance on ALFWorld, Search-based QA, and WebShop.} We report success rate, answer accuracy, and task score and success rate, respectively. All metrics are percentages. We evaluate each method four times and report the mean and sample standard deviation. Overall Avg equally weights the three benchmarks. \textbf{Bold} and \underline{underlined} values indicate the best and second best results within the model.}
\label{tab:pace_baselines_4b}
\end{table}

\section{ALFWorld Ablation Details}
\label{app:pace_additional_ablation}
All local variants share ten full warmup iterations, error localization, candidate validity and restoration rules, gamefile deduplication, incidence weighting, and local group limits.
Unfilled allocations become full rollouts, so equal caps do not equalize realized local group counts.
Recent-failure local practice uses only valid contexts from the most recent full rollout batch, without earlier candidates, progress ranking, or case priority scores.
The unrestricted random condition samples categories without requiring positive progress.
The factorial conditions share the $G>0$ eligibility rule and cross random or progress-ranked categories with random or priority-based contexts.
The incidence alternative replaces progress ranking with current smoothed incidence ranking. Both ranked rules select up to six categories by rank and two at random from the remaining eligible set.

The $C$-only condition retains progress ranking and incidence weighting. It is distinct from random category selection with the complete context score, although both reach 87.96\%.
The complete selector exceeds $C$ alone by 4.74 percentage points.
Component removals are separate interventions, not an additive decomposition of the total gain.
Appendix~\ref{app:pace_statistics} gives the factorial interaction calculation.

\section{Additional Training Analysis}
\label{app:pace_training_analysis}
\subsection{Nominal Query Budget Calculation}

Figure~\ref{fig:pace_data_fraction}(c) compares Qwen3-4B on ALFWorld across cumulative nominal query counts, expressed as percentages of a common reference budget.
PACE achieves higher success than OPID and GRPO at all five displayed budget levels.
At 60\% of the reference query budget, PACE reaches approximately 70.85\% success.
Linear interpolation between OPID's 80\% and 100\% points places the same success level at approximately 88.22\%.
The corresponding relative reduction is $1-60/88.22\approx32\%$.
This estimate compares nominal query counts and does not measure total training cost.

\subsection{Performance across ALFWorld Task Types}
\begin{figure}[t]
 \centering
 \includegraphics[width=0.75\textwidth]{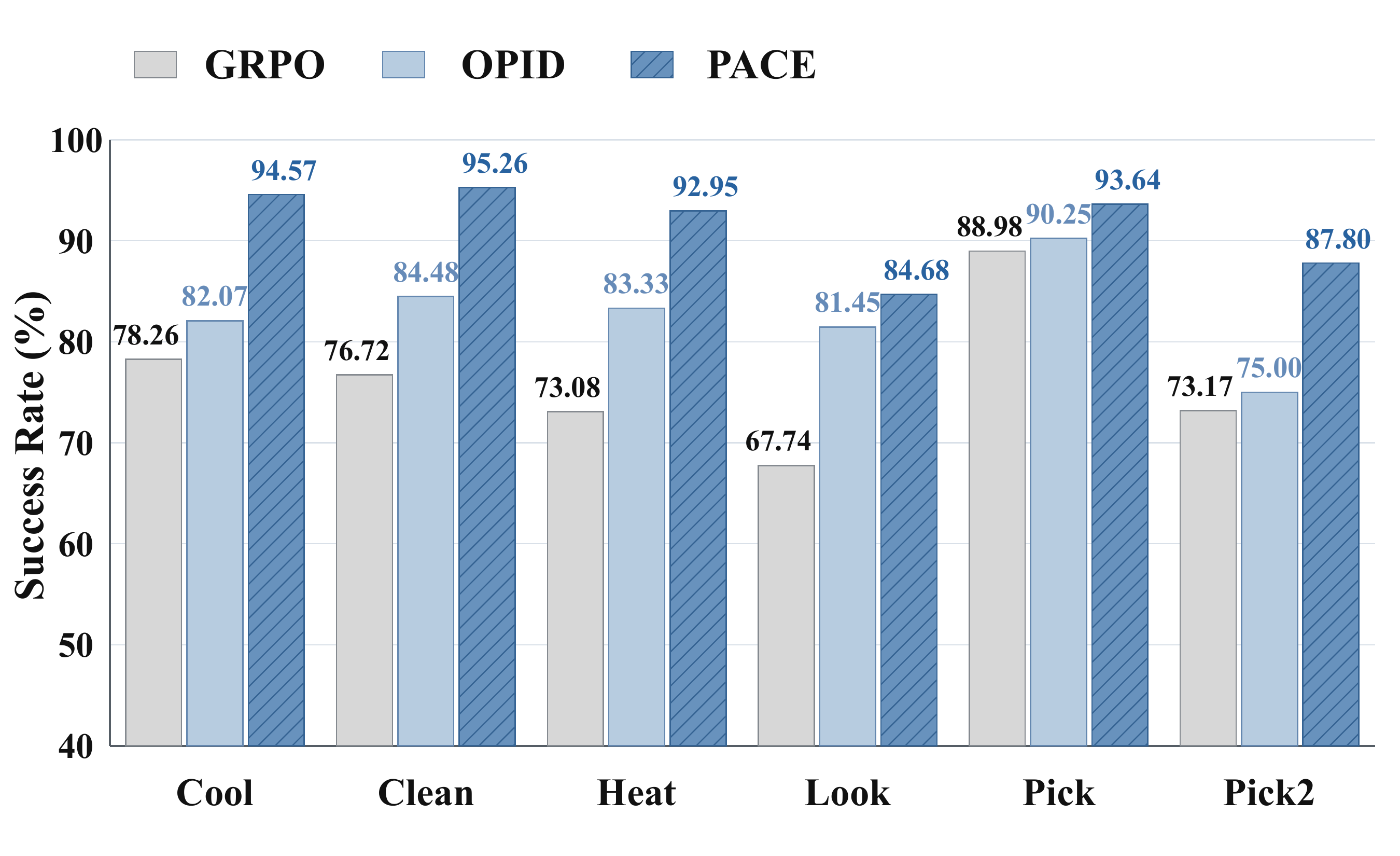}
 \caption{Qwen3-4B success across six ALFWorld task types on the Combined Seen and Unseen evaluation set.}
 \label{fig:pace_alfworld_types}
\end{figure}

Figure~\ref{fig:pace_alfworld_types} compares Qwen3-4B across the six ALFWorld task types on the Combined evaluation set. PACE exceeds GRPO and OPID in all six categories. The comparison shows gains across task types within the combined Seen and Unseen evaluation.

\section{Evolution of Error Pool Composition}
\label{app:pace_error_dynamics}

\begin{figure}[!t]
 \centering
 \includegraphics[width=0.85\textwidth]{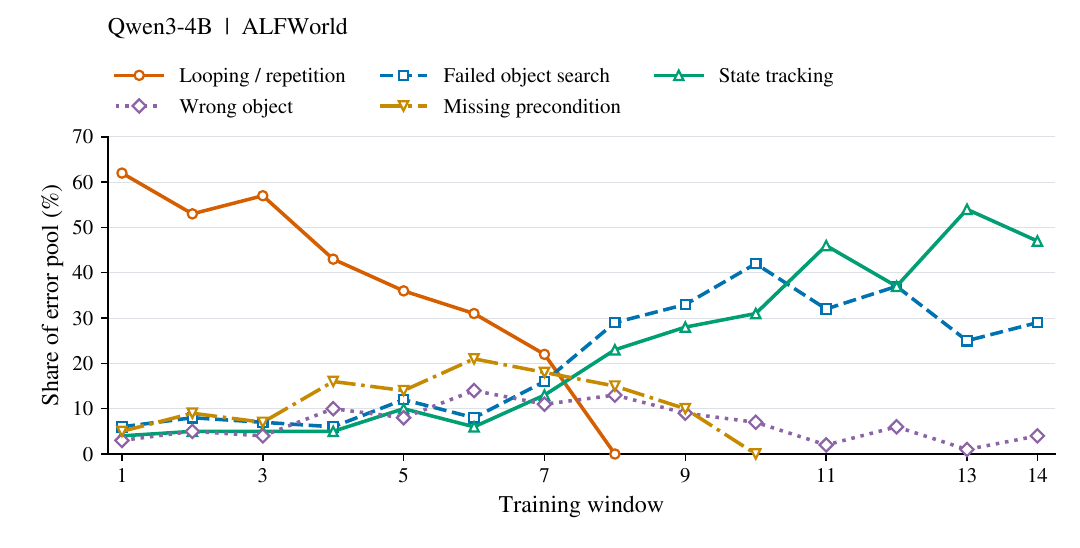}
 \caption{Composition of the error pool during Qwen3-4B training on ALFWorld. Each point represents a reported training window. The horizontal axis indexes windows in their original order. Shares use the entire error pool as their denominator and are not renormalized over the five displayed categories. Curves stop at their last observed point.}
 \label{fig:pace_error_dynamics}
\end{figure}

We examine how the composition of the error pool changes during Qwen3-4B training on ALFWorld.
Figure~\ref{fig:pace_error_dynamics} reproduces the reported shares for five error categories across ordered training windows.
The curves preserve the recorded values for each window without smoothing.

\paragraph{Changing residual errors.}
Looping or repetition initially accounts for 62\% of the pool and falls to zero at the eighth reported window.
State tracking and failed object search jointly increase from 10\% in the first window to 76\% in the last, becoming the dominant displayed categories.
Missing preconditions peak at 21\% before falling to zero at the tenth window.
The pool therefore presents a changing mix of difficulties rather than a fixed category distribution.

Pool shares reflect admission and retention as well as the policy's errors: a larger share need not imply more absolute errors.
These shares are distinct from the full rollout incidence used to compute learning progress in Eq.~\ref{eq:pace_progress}.

\paragraph{Error reduction on a fixed evaluation set.}
A complementary analysis evaluates 16 checkpoints from a Qwen3-4B ALFWorld run, at intervals of 10 steps from step 0 to 150, on the same 274 tasks.
Each checkpoint uses one evaluation with inference seed 0 and temperature 0.4.
Success is determined by the environment; Qwen3.8-Flash-125B assigns non-exclusive error labels to complete failed trajectories, with each label counted once per trajectory.
The six labels cover looping or no progress, navigation or search, preconditions or ordering, state tracking, object or container confusion, and invalid actions.
From step 0 to 150, success increases from 28.10\% to 83.94\%, and failed tasks decrease from 197 to 44.
Looping or no-progress labels decrease from 179 to 41, while navigation or search labels decrease from 118 to 30.

\paragraph{Changing residual composition.}
For this evaluation analysis, a category's share is its failed-trajectory count divided by the total count across the six error labels.
These shares describe label assignments, distinct from the retained pool and its first-error diagnoses in Figure~\ref{fig:pace_error_dynamics}.
Precondition or ordering labels decrease from 43 at step 0 to none observed at step 150, reducing their share from 11.08\% to 0\%.
State-tracking labels decrease from 27 to nine, while their share rises from 6.96\% to 10.34\%.
Thus, state tracking becomes relatively more prominent as errors decrease at different rates.
Looping remains the most common label at both endpoints, with shares of 46.13\% and 47.13\%.

\paragraph{Progressive error exposure.}
A possible mechanism is that resolving an earlier obstacle allows execution to reach a later decision, exposing another weakness that was previously masked.
The aggregate trends motivate this hypothesis; establishing the sequence requires paired trajectory diagnoses or interventions.
Together, the pool and evaluation analyses motivate refreshing error statistics as training proceeds.
PACE allocates categories using positive observed learning progress in Eq.~\ref{eq:pace_progress}, while current error incidence separately determines the relative weight of local learning updates in Eq.~\ref{eq:pace_relative_weight}.

\section{Diagnostic and Skill Prompts}
\label{app:pace_prompts}
This section gives the ALFWorld actor, diagnostic, and skill extraction templates. Braced fields are replaced at runtime. The diagnostic model receives a single user message and no separate system message. The same analysis supplies both error diagnosis and skill feedback. The shared error labels used in all three environments are specified in Appendix~\ref{app:pace_protocol}.

\definecolor{PACEPromptBorder}{RGB}{173,193,219}
\definecolor{PACEPromptTitle}{RGB}{32,63,101}
\definecolor{PACEPromptHeader}{RGB}{240,244,250}
\newsavebox{\pacepromptcontent}
\newenvironment{paceprompt}[1]{%
  \par\smallskip\noindent
  \begingroup\setlength{\fboxsep}{6pt}\setlength{\fboxrule}{0.6pt}%
  \begin{lrbox}{\pacepromptcontent}%
  \begin{minipage}{\dimexpr\linewidth-2\fboxsep-2\fboxrule\relax}%
  \footnotesize\raggedright\rmfamily
  \setlength{\parindent}{0pt}\setlength{\parskip}{2pt}%
  {\setlength{\fboxsep}{4pt}%
   \colorbox{PACEPromptHeader}{\parbox{\dimexpr\linewidth-8pt\relax}{%
     \centering\rmfamily\bfseries\color{PACEPromptTitle}#1}}}\par\smallskip
}{%
  \end{minipage}\end{lrbox}%
  \fcolorbox{PACEPromptBorder}{white}{\usebox{\pacepromptcontent}}%
  \endgroup\par\penalty0\smallskip
}

\subsection{Actor Prompts}
\begin{paceprompt}{Actor prompt: initial context}
You are an expert agent operating in the ALFRED Embodied Environment.\par
Your current observation is: \{current\_\allowbreak{}observation\}\par
Your admissible actions of the current situation are: [\{admissible\_\allowbreak{}actions\}].\par
\par
Now it's your turn to take an action.\par
You should first reason step-by-step about the current situation. This reasoning process MUST be enclosed within \textless{}think\textgreater{} \textless{}/think\textgreater{} tags. \par
Once you've finished your reasoning, you should choose an admissible action for current step and present it within \textless{}action\textgreater{} \textless{}/action\textgreater{} tags.\par
\end{paceprompt}

\begin{paceprompt}{Actor prompt: interaction history}
You are an expert agent operating in the ALFRED Embodied Environment. Your task is to: \{task\_\allowbreak{}description\}\par
Prior to this step, you have already taken \{step\_\allowbreak{}count\} step(s). Below are the most recent \{history\_\allowbreak{}length\} observations and the corresponding actions you took: \{action\_\allowbreak{}history\}\par
You are now at step \{current\_\allowbreak{}step\} and your current observation is: \{current\_\allowbreak{}observation\}\par
Your admissible actions of the current situation are: [\{admissible\_\allowbreak{}actions\}].\par
\par
Now it's your turn to take an action.\par
You should first reason step-by-step about the current situation. This reasoning process MUST be enclosed within \textless{}think\textgreater{} \textless{}/think\textgreater{} tags.\par
Once you've finished your reasoning, you should choose an admissible action for current step and present it within \textless{}action\textgreater{} \textless{}/action\textgreater{} tags.\par
\end{paceprompt}

The Qwen chat template sets built-in thinking to false, while the visible prompt requests generated reasoning and action fields. Skills, error labels, and case scores do not enter the actor prompt.

\subsection{Joint Diagnosis and Skill Extraction}
The complete analyzer prompt is shown in Figure~\ref{fig:pace_analyzer_prompt}. The following instructions instantiate \textnormal{episode\_\allowbreak{}skill\_\allowbreak{}instruction} for successful and failed episodes.

\begin{paceprompt}{Episode skill: successful trajectory}
Write one episode\_\allowbreak{}skill that extracts the successful trajectory into workflow: the core decision rule and action ordering that made this trajectory work.\par
\end{paceprompt}

\begin{paceprompt}{Episode skill: failed trajectory}
Write one episode\_\allowbreak{}skill that extracts the failed trajectory into avoidance rules: the core mistake and warning signs that agent should avoid.\par
\end{paceprompt}

\begin{paceprompt}{Episode serialization: one step}
Step \{step\_\allowbreak{}index\}\par
Observation: \{observation\}\par
Response: \{full\_\allowbreak{}model\_\allowbreak{}response\}\par
Return: \{step\_\allowbreak{}return\_\allowbreak{}if\_\allowbreak{}available\}\par
\end{paceprompt}

Both successes and failures are analyzed, with at most five step skills. Invalid analyses produce zero skill distillation advantage as described in Appendix~\ref{app:pace_optimization_details}. Only eligible failed full trajectories supply entries in the error pool.

\begin{paceprompt}{Analyzer prompt: diagnosis and skills}
Analyze the following agent episode and return ONLY valid JSON.\par
\par
You need to complete the skill fields and the trajectory diagnosis:\par
1. Write a concise episode\_\allowbreak{}summary.\par
2. \{episode\_\allowbreak{}skill\_\allowbreak{}instruction\}\par
3. Provide concise, action-oriented decision skills for at most \{max\_\allowbreak{}skill\_\allowbreak{}count\} critical step(s) from the candidate set as entries in step\_\allowbreak{}skills. Use the full episode to infer the skill, but phrase each skill as advice the policy can act on at that step.\par
\par
\textbf{Important constraints:}\par
- Step indexing is 0-based: step 0 is the first step of the trajectory.\par
- Use the task description together with the episode context to judge progress and mistakes.\par
- Use the full episode context to identify what each critical step should have done better.\par
- Each step\_\allowbreak{}skills value should be one short imperative sentence for the policy at that step.\par
- Write step\_\allowbreak{}skills as policy-facing skills, not as retrospective explanation of the trajectory.\par
- earliest\_\allowbreak{}error\_\allowbreak{}step is the first policy step that caused the trajectory to go wrong. It is a 0-based integer, or null for a successful episode with no error.\par
- error\_\allowbreak{}type must be one of: invalid\_\allowbreak{}action, missing\_\allowbreak{}precondition, failed\_\allowbreak{}object\_\allowbreak{}search, wrong\_\allowbreak{}object, wrong\_\allowbreak{}receptacle, state\_\allowbreak{}tracking, loop\_\allowbreak{}or\_\allowbreak{}repetition, inefficient\_\allowbreak{}plan, other, none.\par
- error\_\allowbreak{}reason briefly explains why that first error is causal.\par
- opsd\_\allowbreak{}hint is one general, actionable rule in the form: when CONDITION, do/do not ACTION, otherwise CONSEQUENCE. Do not mention a turn number or this particular trajectory.\par
- judge\_\allowbreak{}confidence is a number from 0 to 1.\par
- Return only these top-level fields: episode\_\allowbreak{}summary, episode\_\allowbreak{}skill, step\_\allowbreak{}skills, earliest\_\allowbreak{}error\_\allowbreak{}step, error\_\allowbreak{}type, error\_\allowbreak{}reason, opsd\_\allowbreak{}hint, judge\_\allowbreak{}confidence.\par
- The chosen steps are exactly the keys present in step\_\allowbreak{}skills.\par
\par
\textbf{Return format:}\par
\{\par
\hspace*{1.0em}"episode\_\allowbreak{}summary": "string",\par
\hspace*{1.0em}"episode\_\allowbreak{}skill": "string",\par
\hspace*{1.0em}"step\_\allowbreak{}skills": \{\par
\hspace*{2.0em}"0": "skill for step 0",\par
\hspace*{2.0em}"2": "skill for step 2"\par
\hspace*{1.0em}\},\par
\hspace*{1.0em}"earliest\_\allowbreak{}error\_\allowbreak{}step": 2,\par
\hspace*{1.0em}"error\_\allowbreak{}type": "missing\_\allowbreak{}precondition",\par
\hspace*{1.0em}"error\_\allowbreak{}reason": "brief causal diagnosis",\par
\hspace*{1.0em}"opsd\_\allowbreak{}hint": "When a required precondition is missing, establish it before acting. Otherwise the action will fail and waste the step budget.",\par
\hspace*{1.0em}"judge\_\allowbreak{}confidence": 0.9\par
\}\par
\par
\textbf{Episode context:}\par
- Task description: \{task\_\allowbreak{}description\_\allowbreak{}or\_\allowbreak{}not\_\allowbreak{}available\}\par
- episode\_\allowbreak{}success: \{success\textbar{}failure\textbar{}unknown\}\par
- Candidate step indices: \{candidate\_\allowbreak{}step\_\allowbreak{}indices\}\par
- Interaction trajectory: \{formatted\_\allowbreak{}episode\_\allowbreak{}steps\}\par
\end{paceprompt}
\begingroup
\makeatletter\def\@captype{figure}\makeatother
\caption{Complete joint diagnostic and skill-extraction prompt. Braced fields are replaced at runtime; the episode skill instruction and step serialization template are given in Appendix~\ref{app:pace_prompts}.}
\label{fig:pace_analyzer_prompt}
\endgroup

\end{document}